\documentclass{article}
\usepackage{field_preprint,times}

\usepackage{amsmath,amsfonts,bm}

\def\eqref#1{equation~\ref{#1}}

\def\1{\bm{1}}

\DeclareMathAlphabet{\mathsfit}{\encodingdefault}{\sfdefault}{m}{sl}
\SetMathAlphabet{\mathsfit}{bold}{\encodingdefault}{\sfdefault}{bx}{n}

\usepackage{hyperref}
\usepackage{url}
\usepackage{amsmath,amssymb}
\usepackage{booktabs}
\usepackage{multirow}
\usepackage{array}
\usepackage{tabularx}
\usepackage{graphicx}
\usepackage{enumitem}
\usepackage{xcolor}
\DeclareRobustCommand{\rev}[1]{{\color{black}#1}}
\newenvironment{revblock}{\par\begingroup\color{black}}{\par\endgroup}
\newsavebox{\revtablebox}
\newenvironment{revtablefit}{\begin{lrbox}{\revtablebox}\color{black}}{%
  \end{lrbox}%
  \ifdim\wd\revtablebox>\linewidth
    \resizebox{\linewidth}{!}{\usebox{\revtablebox}}%
  \else
    \usebox{\revtablebox}%
  \fi}
\newcolumntype{P}[1]{>{\raggedright\arraybackslash}p{#1}}
\newcolumntype{Y}{>{\raggedright\arraybackslash}X}

\title{FIELD: A Prospective Cross-Sport Benchmark for Language-Model Forecasting and Information Use}
\author{%
\normalsize
Yiran~Zhao$^{1}$\quad Lu~Zhou$^{1,5,6,*}$\quad Ruyi~Chen$^{1}$\quad Chiyu~Zhang$^{1}$\\[0.35em]
Jiaqi~Tang$^{7}$\quad Xiaogang~Xu$^{2,3,4,8,\dagger}$\quad Jiafei~Wu$^{2,3,4,8}$\\[0.35em]
Liming~Fang$^{1}$\quad Zhe~Liu$^{2,3,4,*}$\\[0.65em]
\begingroup\footnotesize
$^{1}$Nanjing University of Aeronautics and Astronautics\\[0.12em]
$^{2}$Ningbo Global Innovation Center, Zhejiang University\\[0.12em]
$^{3}$School of Software Technology, Zhejiang University\\[0.12em]
$^{4}$Innovation and Management Center, School of Software Technology (Ningbo), Zhejiang University\\[0.12em]
$^{5}$Collaborative Innovation Center of Novel Software Technology and Industrialization\\[0.12em]
$^{6}$Network and Data Security Key Laboratory of Sichuan Province\\[0.12em]
$^{7}$Hong Kong University of Science and Technology, Hong Kong, China\\[0.12em]
$^{8}$OceanMind\\[0.4em]
$^*$Corresponding authors.\quad $^\dagger$Project leader.
\endgroup
}

\hypersetup{%
  pdftitle={FIELD: A Prospective Cross-Sport Benchmark for Language-Model Forecasting and Information Use},%
  pdfauthor={Yiran Zhao, Lu Zhou, Ruyi Chen, Chiyu Zhang, Jiaqi Tang, Xiaogang Xu, Jiafei Wu, Liming Fang, Zhe Liu},%
  pdfsubject={Preprint}%
}

\begin{document}
\maketitle


\begin{abstract}
Forecasting unresolved events requires models to use evolving evidence, express uncertainty, and update beliefs, yet how observable information use and belief updating relate to forecast quality remains unclear. Sports provide a natural testbed for studying these relationships, with scheduled events, verifiable outcomes, and meaningful intermediate states. We introduce \textbf{FIELD}, a dynamic, prospective cross-sport benchmark for early and near-event forecasting of how sporting events unfold and end. FIELD freezes forecasts and observable workflow records before each event, enabling assessment of both predictive quality and information use. We evaluate seven frontier language-model systems on 232 football, basketball, and baseball events. Across sports, forecast performance is strongest for final Outcome, while richer score distributions and trajectories remain harder. We further find that better trajectory forecasts are associated with better outcome forecasts; observable workflow does not reliably track forecast quality; and later forecasts mostly refine probabilities rather than change the leading prediction. A separate \emph{STEP} study prospectively tests whether these findings can be translated into a structured forecasting procedure, with effects varying substantially across events. \rev{A subsequent prospective cohort provides independent evidence for the trajectory--Outcome association and further tests diagnosis-motivated forecasting procedures, illustrating FIELD's role as a continuously usable evaluation and research framework.}
\end{abstract}

\section{Introduction}
\label{sec:introduction}


Forecasting real-world future events is emerging as an important application of LLMs and research agents~\citep{miromind2026miroflow,lopezlira2026chatgptstock,metaculusForecastingTools}. Beyond its value for decisions under uncertainty, forecasting evaluation provides a demanding test of core model capabilities: integrating incomplete and evolving evidence, expressing uncertainty probabilistically, and revising judgments as new information arrives. Accordingly, recent work has increasingly studied language-model forecasting through forecasting agents, dynamic benchmarks, and continuously refreshed unresolved questions~\citep{halawi2024forecasting,karger2025forecastbench,liu2026futurex,yang2026prophet}.


Rigorous forecasting evaluation increasingly follows a prospective and probabilistic paradigm: forecasts are collected at fixed prediction times to prevent access to future information~\citep{paleka2026pitfalls}, and, once events resolve, the submitted probabilities are evaluated with proper scoring rules~\citep{gneiting2007proper}. Yet predictive performance alone shows how well a system forecasts, not what characterizes strong forecasting or how information use and belief updating relate to forecast quality. Similar scores may arise from very different workflows, while well-supported evidence can still be translated into poor probabilistic judgments. Recent work has therefore begun to examine forecasting pipelines, information acquisition, evidence grounding, and belief revision alongside forecast outcomes~\citep{yang2026prophet,yuan2026evolvecast,chi2026worldreasoner}.


Yet differences in tasks and resolution criteria complicate such joint evaluation across domains. We therefore focus on sports as a structured testbed. Sports events are scheduled in advance, recur at scale, resolve against public records, and retain meaningful uncertainty until resolution. They also expose richer future structure than a winner label alone, supporting linked forecasts of final outcome, score distribution, and intermediate game states. Sports forecasting further involves time-sensitive information gathering and integration; when retrieval and workflow traces are exposed, these processes can be studied alongside the forecasts they produce. Broad forecasting benchmarks such as FutureX include sports among many domains~\citep{liu2026futurex}, while dedicated prospective sports benchmarks provide fine-grained evaluation within football~\citep{schroeder2026llmsoccerarena,wang2026worldcuparena}. Yet broad coverage and single-sport depth leave a question: which patterns of forecasting competence recur across sports? A shared cross-sport protocol allows us to examine these patterns across different event structures while preserving sport-specific semantics.

\begin{figure}[t]
    \centering
    \includegraphics[width=\textwidth]{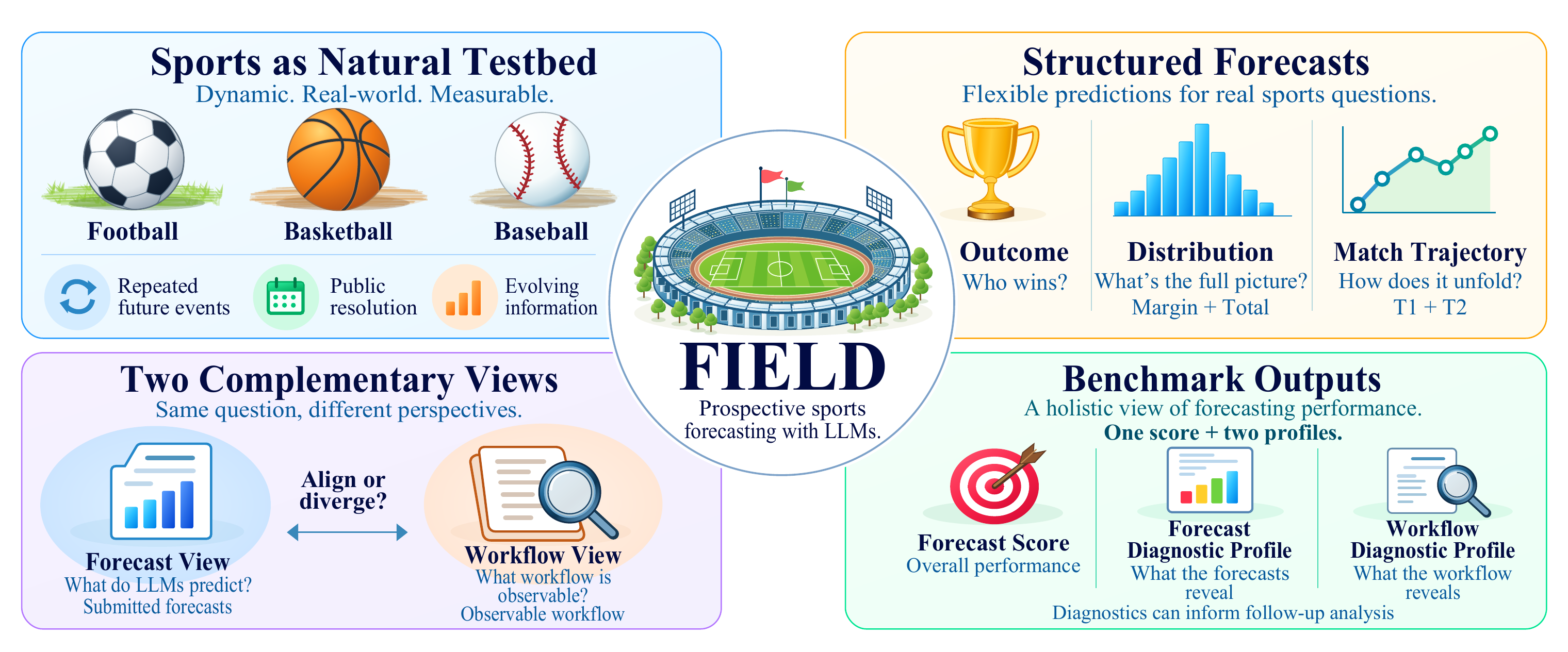}
    \caption{\textbf{Conceptual overview of FIELD.}
    Sports provide repeated, prospectively observable events with public outcomes and evolving information.
    FIELD maps each event into three forecast facets---Outcome, Distribution, and Match Trajectory---and evaluates the submitted forecast and observable workflow through complementary Forecast and Workflow views. Only forecast quality contributes to the Forecast Score; complementary diagnostic profiles support deeper analysis and future system design.}
    \label{fig:field_overview}
\end{figure}


We introduce \textbf{FIELD}, a dynamic, prospective cross-sport benchmark for measuring and studying language-model forecasting (Figure~\ref{fig:field_overview}). FIELD maps heterogeneous sports onto three linked forecast facets---Outcome (final result), Distribution (final-score uncertainty), and Match Trajectory (intermediate game states)---evaluated at $H_1=T-24\mathrm{h}$ and $H_2=T-2\mathrm{h}$ under provider-Native and shared-Controlled settings (Sec.~\ref{sec:forecast_collection}). FIELD pairs a \emph{Forecast View} of predictive quality with a \emph{Workflow View} of observable information use (Sec.~\ref{sec:framework}). These views allow us to examine whether stronger forecasts are accompanied by stronger measured workflows, and where they diverge.

We instantiate FIELD on 232 sporting events across football, basketball, and baseball, evaluating seven frontier language-model systems\rev{. The resulting leaderboard summarizes deployed-system performance on a frozen prospective cohort, while the two-view diagnostics ask which forecasting patterns extend beyond that single ordering. A subsequent, independently collected cohort allows us to revisit these patterns on new unresolved events without altering the original benchmark results}. Across sports, forecast performance is strongest for final Outcome, while richer score distributions and match trajectories remain more challenging. FIELD's diagnostics reveal three patterns: \textbf{(1)} more accurate forecast records tend to include more accurate trajectory predictions and, in some settings, greater attention to intermediate game states; \textbf{(2)} observable workflow and forecast quality show some local associations but no stable overall correspondence; and \textbf{(3)} as events approach, forecasts usually refine existing probabilities rather than reverse the leading prediction.

These findings motivate testable hypotheses for forecasting-system design: modeling match trajectories, mapping evidence to probabilities, and revisiting earlier premises when updating forecasts. We probe them in a separate prospective 68-event \emph{STEP} study: 20 of 59 fully paired events show positive mean gains, with at least 4 of 6 models improving. Mixed effects in the remaining fully paired events leave when and how these interventions help an open empirical question. Our contributions are threefold:

\begin{itemize}[leftmargin=*,nosep]
    \item \textbf{A dynamic, prospective cross-sport benchmark.}
    To our knowledge, FIELD is the first prospective LLM benchmark to unify Outcome, Distribution, and Match Trajectory forecasting across sports, with seven systems evaluated on 232 events.
    
    \item \textbf{A two-view paradigm for forecasting evaluation.}
    We introduce complementary Forecast and Workflow views to separately assess predictive quality and observable information use, enabling joint diagnosis beyond aggregate scores.

    \item \textbf{Testable directions for forecasting-system design.}
    FIELD's diagnostic findings motivate design hypotheses, which an exploratory prospective STEP study probes on new events.
\end{itemize}

\section{Related Work}
\label{sec:related_work}

\subsection{LLM Forecasting and Its Evaluation}

Forecasting has become an important setting for evaluating language-model judgment under uncertainty. Modern systems do more than emit a final label: they retrieve time-bounded information, combine heterogeneous evidence, express uncertainty probabilistically, and may revise beliefs as new evidence arrives~\citep{halawi2024forecasting,ye2024mirai,liu2026futurex,yang2026prophet,yuan2026evolvecast}. Correspondingly, forecasting benchmarks span several temporal protocols, from historical cutoffs and news-based questions~\citep{jin2021forecastqa,zou2022autocast}, to repeatedly refreshed unresolved events~\citep{karger2025forecastbench,liu2026futurex}, continuous evaluation against incoming information~\citep{dai2025dailyoracle}, and controlled pastcasting within frozen historical information environments~\citep{wildman2025btf}. Evaluation has also expanded beyond final correctness to proper probabilistic scoring, calibration, consistency, updating, and tighter control of temporal validity~\citep{gneiting2007proper,paleka2025consistency,yuan2026evolvecast,paleka2026pitfalls}. These advances make forecasting evaluation increasingly realistic, but aggregate scores still reveal little about how forecasts are formed.

\subsection{Sports as a Testbed for Real-World Forecasting}

Sports provide a particularly structured setting for real-world forecasting: events are scheduled in advance, outcomes resolve objectively, information changes rapidly before the event, and uncertainty remains meaningful until resolution~\citep{spann2009sports,wunderlich2020betting}. Recent studies around the 2026 FIFA World Cup extend beyond winner prediction to compare information access, prompting and forecast horizons, detailed match and tournament targets, autonomous search, and market-based baselines~\citep{schroeder2026llmsoccerarena,wang2026worldcuparena,ding2026wcagents,shianifar2026aiworldcup}. SPORTU and SportR further show that heterogeneous sports can share evaluation abstractions while retaining sport-specific semantics, though for multimodal understanding and reasoning rather than prospective probabilistic forecasting~\citep{xia2025sportu,xia2026sportr}. Together, these efforts leave open a shared cross-sport setting for prospective probabilistic forecasting, making it difficult to determine which forecasting patterns are sport-specific and which generalize across sports. FIELD addresses this gap with a common task and scoring framework for Outcome, Distribution, and Match Trajectory while preserving sport-specific semantics.

\subsection{Forecast Outcomes and Observable Forecasting Processes}

A parallel line of work has begun to examine observable forecasting processes. Forecasting agents have been decomposed into research and judgment stages, observable research traces have been analyzed, and belief revision has been studied as new information arrives~\citep{yang2026prophet,liptay2026btf2,yuan2026evolvecast}. WorldReasoner likewise evaluates forecast outcomes together with temporally valid evidence and explicit reasoning structure, and identifies the conversion of grounded evidence into forecast probabilities as an important remaining challenge~\citep{chi2026worldreasoner}. Methods for factuality and citation grounding further support the evaluation of externally verifiable evidence~\citep{min2023factscore,gao2023alce}, while work on reasoning faithfulness cautions against treating generated rationales as transparent access to latent reasoning~\citep{lanham2023faithfulness}. Although recent studies explore forecasting processes, how observable information use relates to forecast quality remains insufficiently understood. FIELD examines this relationship through separate evaluation and joint analysis of the same prospective records.

\section{FIELD Framework and Methodology}
\label{sec:method}

\begin{figure}[t]
\centering
    \includegraphics[width=\textwidth]{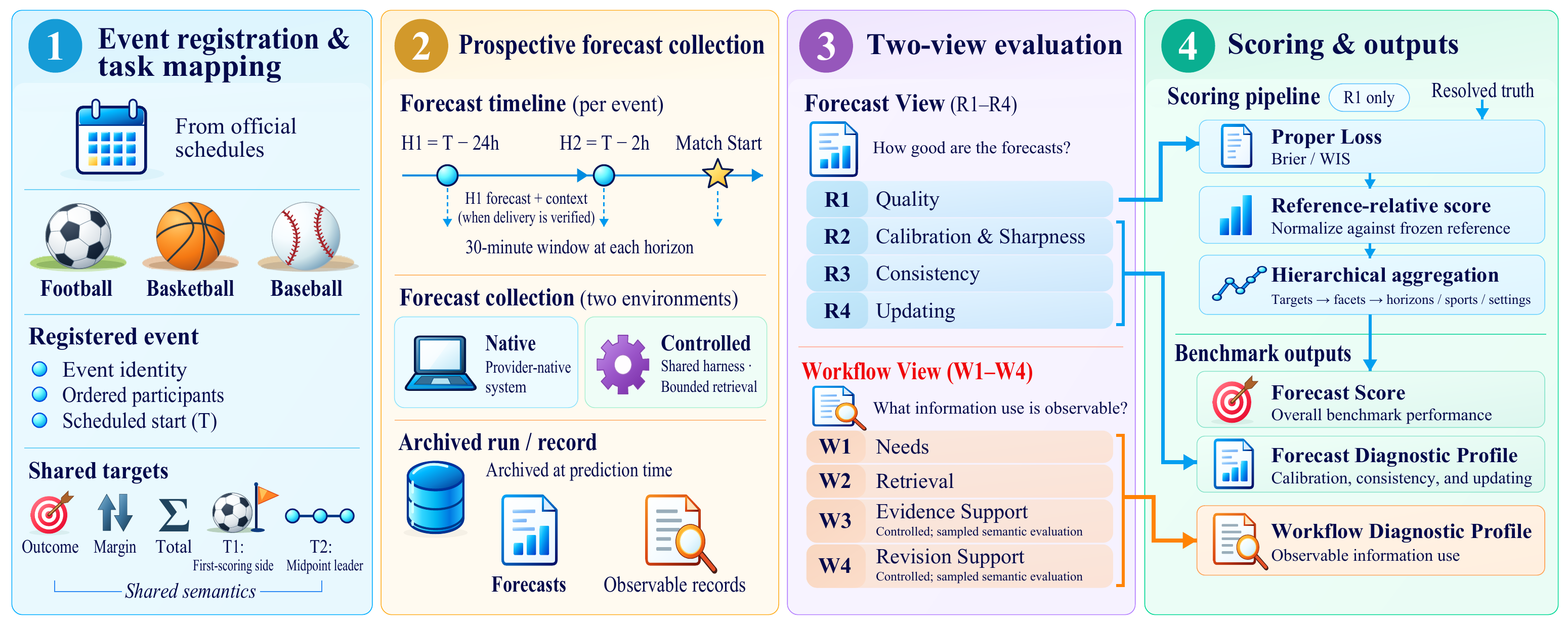}
    \caption{\textbf{FIELD operational pipeline.} \textbf{1}: register future events and map shared cross-sport targets (\S\ref{sec:prospective_task}); \textbf{2}: collect and archive forecasts and observable records under two settings and two pre-event horizons (\S\ref{sec:forecast_collection}); \textbf{3}: evaluate Forecast and Workflow views separately (\S\ref{sec:framework}); \textbf{4}: normalize forecast quality against frozen references and aggregate benchmark scores (\S\ref{sec:scoring}).}
    \label{fig:pipeline}
\end{figure}

FIELD turns unresolved sporting events into time-stamped prospective forecasting records through four stages. First, we register future events and map heterogeneous sports onto a shared forecasting task (\S\ref{sec:prospective_task}). Second, we collect forecasts prospectively under fixed temporal and information conditions (\S\ref{sec:forecast_collection}). Third, each archived run is evaluated through separate Forecast and Workflow views (\S\ref{sec:framework}). Finally, forecast quality is normalized against frozen historical references and aggregated into benchmark outputs (\S\ref{sec:scoring}). Figure~\ref{fig:pipeline} summarizes this end-to-end pipeline; Appendices~\ref{app:protocols}--\ref{app:scoring} detail execution protocols, truth resolution, and statistical procedures.

\subsection{Prospective Registration and Cross-Sport Forecasting Task}
\label{sec:prospective_task}

FIELD begins by registering unresolved sporting events before forecasting and mapping football, basketball, and baseball onto a shared five-target task: final Outcome, final-score Margin (score difference) and Total (combined score), and two intermediate-state targets, $T1$ and $T2$. These targets form three connected forecast facets. \textbf{Outcome} is the final categorical result; \textbf{Distribution} represents final-score uncertainty through Margin ($S_a-S_b$) and Total ($S_a+S_b$), each submitted as five predictive quantiles ($q_{.10},q_{.25},q_{.50},q_{.75},q_{.90}$); and \textbf{Match Trajectory} captures how the event unfolds through $T1$, the first scoring side, and $T2$, the leader/tie state at a sport-specific midpoint---halftime in football, the end of the second quarter in basketball, and the state after five completed innings in baseball. \rev{Because Distribution elicits predictive quantiles rather than a single point estimate, a narrow quantile interval centered near zero Margin directly expresses high confidence in a tight game, with WIS balancing interval width against penalties when the realized outcome falls outside the predictive intervals (Appendix~\ref{app:scoring}).} Football additionally permits a draw for Outcome and \texttt{no\_score} for $T1$. Each event's sport, participant ordering, scheduled start time, and side-a/side-b orientation are fixed before forecasts are collected, providing a common task abstraction while preserving sport-specific semantics. These three sports constitute the present instantiation of FIELD rather than the framework's fixed scope. Additional sports \rev{and newly scheduled cohorts} can be incorporated \rev{continuously} \rev{under the same pre-event freezing protocol whenever} events can be registered prospectively, targets \rev{resolve} objectively, and shared targets admit clear sport-specific realizations. Complete category spaces, target definitions, and target-level truth-resolution rules for the present instantiation are given in Appendix~\ref{app:truth}.

\begin{table}[t]
\caption{\textbf{FIELD two-view evaluation framework.}
Only R1 contributes to the aggregate Forecast Score; R2--R4 and W1--W4 are diagnostic measurements.
Complete forecast-metric and workflow-diagnostic definitions are provided in Appendices~\ref{app:scoring} and~\ref{app:workflow}.}
\label{tab:field_framework}
\centering
\footnotesize
\setlength{\tabcolsep}{1.8pt}
\renewcommand{\arraystretch}{1.10}
\begin{tabularx}{\textwidth}{@{}P{1.35cm}P{1.90cm}YY@{}}
\toprule
\textbf{View} & \textbf{Dimension} & \textbf{What it asks} & \textbf{Main measurement} \\
\midrule

\multirow{4}{*}{\textbf{Forecast}}
& R1 Forecast Quality
& Did the model assign good probabilities to what eventually occurred?
& Brier/WIS proper losses; reference-relative score (Appendix~\ref{app:scoring}). \\
\cmidrule(lr){2-4}

& R2 Calibration \& Sharpness
& Does stated uncertainty match empirical outcomes without being unnecessarily diffuse?
& Top-label ECE; predictive-interval coverage and width (\S\ref{app:r2}). \\
\cmidrule(lr){2-4}

& R3 Forecast Consistency
& Is the submitted forecast numerically valid and coherent across related targets?
& Probability/quantile validity; necessary coherence violations (\S\ref{app:r3}). \\
\cmidrule(lr){2-4}

& R4 Forecast Updating
& How does the forecast change as the event approaches, and does realized loss improve?
& Forecast movement; $H_1\!\rightarrow H_2$ realized-loss gain (\S\ref{app:r4}). \\

\midrule

\multirow{4}{*}{\textbf{Workflow}}
& W1 Information Needs
& What information does the model say it needs, and does it pursue it?
& Declared information topics; topic-pursuit rate (\S\ref{app:w12}). \\
\cmidrule(lr){2-4}

& W2 Information Retrieval
& What information does the model search for, access, and receive?
& Requested queries/run; opened sources; delivered evidence (\S\ref{app:w12}). \\
\cmidrule(lr){2-4}

& W3 Evidence Support
& Are checkable factual claims supported by prediction-time evidence?
& Conditional evidence-support rate (\S\ref{app:w34}). \\
\cmidrule(lr){2-4}

& W4 Revision Support
& Are stated reasons for changing or retaining a forecast supported by prediction-time evidence?
& Conditional revision-support rate (\S\ref{app:w34}). \\

\bottomrule
\end{tabularx}

\end{table}

\subsection{Prospective Forecast Collection}
\label{sec:forecast_collection}

With the shared cross-sport task defined, FIELD next collects forecasts prospectively at two pre-event horizons, $H_1=T-24\mathrm{h}$ and $H_2=T-2\mathrm{h}$, each with a 30-minute execution window. We evaluate two deployment settings that reflect two common paradigms for using LLMs on complex tasks. \textbf{Native} treats the provider's deployed end-to-end system as the forecasting system itself, including the information-access capabilities exposed by that deployment. \textbf{Controlled} instead uses each model as the backbone of a shared external agent harness with a common task format, bounded retrieval interface, and common procedure. Together, these settings evaluate forecasting in provider-native deployments and under a shared external harness. Detailed retrieval budgets and execution procedures are given in Appendix~\ref{app:protocols}.

The two horizons define a sequential forecasting trajectory for each event. $H_1$ provides the initial forecast. When delivery of the earlier forecast and carried context is verified, $H_2$ can begin from the accepted $H_1$ forecast and the context actually carried forward before seeking new information and submitting an updated five-target forecast. FIELD archives submitted forecasts, observable information records, and the realized $H_1\!\to\!H_2$ lineage from the as-run record. The prospective record for each horizon is fixed when its execution window closes. This preserves the information boundary while capturing both an earlier and a near-event view of the same unresolved event.

\subsection{Two-View Forecast and Workflow Evaluation}
\label{sec:framework}

Once forecasts and their observable records have been archived prospectively, FIELD evaluates them through two complementary perspectives. The \textbf{Forecast View} evaluates the submitted predictions themselves, while the \textbf{Workflow View} characterizes the observable information-seeking and evidence-use process surrounding them. Table~\ref{tab:field_framework} summarizes the eight evaluation dimensions and their main measurements.

\paragraph{Forecast View.}
R1 measures predictive quality with proper scoring rules, so forecasts are rewarded for assigning probability mass accurately rather than only for selecting the eventual outcome. Outcome, $T1$, and $T2$ use normalized Brier loss, which measures the squared discrepancy between the submitted categorical probabilities and the realized outcome. Margin and Total use finite-quantile Weighted Interval Score (WIS), which balances the width of the submitted predictive intervals against penalties when the realized score falls outside them~\citep{brier1950,gneiting2007proper,bracher2021wis}. R2 evaluates calibration and sharpness---whether expressed uncertainty agrees with empirical outcomes and how concentrated that uncertainty is. For categorical forecasts, top-label expected calibration error (ECE) measures the discrepancy between confidence in the most probable category and its empirical frequency of being correct; a well-calibrated set of forecasts assigned roughly 70\% confidence, for example, should realize that category at approximately the same rate. For Margin and Total, predictive-interval coverage measures how often realized scores fall within the submitted intervals, while interval width characterizes their concentration. 

R3 evaluates numerical validity and coherence across related forecast components. Categorical probabilities must form valid distributions, predictive quantiles must remain ordered, and linked targets must satisfy necessary compatibility constraints. In particular, the submitted probability that side $a$ wins should remain compatible with the range implied by the corresponding Margin quantiles. The principal R3 summary reports the rate at which evaluable forecasts violate this necessary Outcome--Margin coherence condition. R4 evaluates temporal updating on matched $H_1$--$H_2$ forecasts. For target $d$, $\Delta L_d=L_{H_1,d}-L_{H_2,d}$, so positive values indicate lower realized loss at $H_2$; the model-level R4 gain summarizes these improvements after reference normalization. Exact formulas and additional diagnostics are provided in Appendix~\ref{app:scoring}, with R2--R4 detailed in \S\ref{app:r2}--\S\ref{app:r4}.

\textbf{Workflow View.} Workflow evaluation uses only artifacts observable at the system boundary; unexposed provider activity and private reasoning are not reconstructed. W1 measures whether information topics declared as needed are subsequently pursued, while W2 characterizes the resulting retrieval trace, including queries, opened sources, and delivered evidence. W3 evaluates whether externally checkable factual claims are supported by evidence available at prediction time, and W4 evaluates whether stated reasons for revising or retaining a forecast are similarly supported. W3/W4 semantic judgments are computed from source-bound prediction-time records and validated against two independent human references. Their reported support rates characterize support among the extracted and evaluated units. Full extraction, sampling, and validation procedures are given in \S\ref{app:w12}--\S\ref{app:human_validation}.

Lower R2 ECE and R3 violation rates indicate more favorable measurements, as do higher R4, W3, and W4 values; W1 and W2 are descriptive rather than intrinsically ordered. Only \textbf{R1 Forecast Quality} contributes to the aggregate Forecast Score. R2--R4 and W1--W4 remain diagnostic measurements, allowing predictive performance and observable forecasting process to be studied together without conflating them.

\subsection{Reference-Normalized Scoring and Benchmark Outputs}
\label{sec:scoring}

The final step is to place heterogeneous forecast targets on a common scale.
FIELD first scores each forecast directly against realized truth, using Brier
loss for Outcome, T1, and T2 and WIS for Margin and Total. Because these raw
losses are not directly comparable across heterogeneous targets, we normalize
them against frozen sport- and target-specific historical references using the standard skill-score transformation from forecast verification
\citep{murphy1988skillscores,wilks2011statistical}. We call the resulting
quantity a reference-relative score and use it for benchmark aggregation;
underlying raw losses are reported in Table~\ref{tab:raw_loss_summary}. For model $m$ in evaluation cell $c$ with eligible event support $I_{m,c}$,
\[
\mathrm{Score}^{\mathrm{ref}}_{m,c}
=
100\left(
1-
\frac{\sum_{i\in I_{m,c}} L^{\mathrm{model}}_{i,c}}
     {\sum_{i\in I_{m,c}} L^{\mathrm{ref}}_{i,c}}
\right).
\]
The reference \rev{serves as} a fixed\rev{, sport- and target-specific} normalization \rev{scale}, with the model and reference evaluated on \rev{the exact} same events. A score of $0$ matches the reference, positive values indicate lower aggregate loss, and negative values indicate higher aggregate loss. The frozen reference uses 120 previously resolved events in each sport--target cell, restricted by a pre-evaluation historical cutoff\rev{; we separately examine sensitivity to competition-matched historical references in Appendix~\ref{app:ref_sensitivity}}.

FIELD then aggregates these normalized scores hierarchically. Outcome forms one facet; Distribution averages Margin and Total; and Match Trajectory averages $T1$ and $T2$. The three facets receive equal weight, followed by equal weighting across the two forecast horizons and the three sports. Native and Controlled scores are computed separately and then equally combined into the final Forecast Score. Full reference construction and aggregation rules are provided in Appendix~\ref{app:scoring}.

\section{FIELD Benchmark Results and Scientific Analysis}
\label{sec:results}

\begin{table}[t]
\caption{\textbf{FIELD forecasting performance and diagnostic profiles.}
Overall and facet scores use the shared valid support in Section~\ref{sec:validation}; diagnostics use their own eligible records or temporal pairs. Panel B reports Controlled W1--W4, with W3/W4 conditional on sampled, extracted units assigned substantive support labels. Only R1 contributes to Overall. Facet scores are reference-relative. Arrows and bold mark favorable observed values where intrinsically ordered; W1/W2 are descriptive. Bold does not imply significant superiority. Definitions and coverage are in Appendices~\ref{app:scoring}--\ref{app:human_validation}.}
\vspace{2mm}
\label{tab:field_full_profile}
\centering
\scriptsize
\setlength{\tabcolsep}{2.3pt}
\renewcommand{\arraystretch}{1.08}

\textbf{Panel A: Forecast View}\vspace{2pt}

\begin{tabular*}{\textwidth}{@{\extracolsep{\fill}}lccccccc@{}}
\toprule
\textbf{Model}
& \multicolumn{4}{c}{\textbf{R1 Forecast Quality}}
& \multicolumn{3}{c}{\textbf{Forecast Diagnostics}} \\
\cmidrule(lr){2-5}\cmidrule(lr){6-8}

& \shortstack{\textbf{Overall}\\Forecast Score $\uparrow$}
& \shortstack{\textbf{Outcome}\\Score $\uparrow$}
& \shortstack{\textbf{Distrib.}\\Score $\uparrow$}
& \shortstack{\textbf{Traj.}\\Score $\uparrow$}
& \shortstack{\textbf{R2}\\ECE (\%)$\downarrow$}
& \shortstack{\textbf{R3}\\Viol. (\%)$\downarrow$}
& \shortstack{\textbf{R4}\\Gain ($\times100$)$\uparrow$} \\
\midrule

Gemini-3.8-flash
& \textbf{16.11}
& \textbf{28.63}
& \textbf{11.53}
& 8.18
& 12.08
& 4.66
& 0.68 \\

Kimi-K3
& 15.44
& 25.81
& 11.36
& \textbf{9.16}
& 10.31
& 2.44
& 0.15 \\

DeepSeek-v4-pro
& 14.54
& 24.44
& 10.24
& 8.95
& \textbf{8.43}
& 2.11
& 0.00 \\

GPT-5.6-sol
& 14.52
& 24.33
& 10.29
& 8.94
& 12.01
& 9.24
& \textbf{2.20} \\

Grok-4.6
& 14.44
& 24.20
& 10.34
& 8.78
& 10.69
& 5.28
& 1.03 \\

Claude-Opus-5
& 12.90
& 24.49
& 7.64
& 6.55
& 11.06
& 14.07
& -1.03 \\

Qwen3.8-max
& 11.80
& 22.31
& 7.23
& 5.85
& 10.08
& \textbf{1.64}
& 1.01 \\

\bottomrule
\vspace{2pt}
\end{tabular*}

\textbf{Panel B: Workflow View (Controlled)}\vspace{2pt}

\begin{tabular*}{\textwidth}{@{\extracolsep{\fill}}lcccc@{}}
\toprule
\textbf{Model}
& \shortstack{\textbf{W1 Information Needs}\\Pursuit (\%)}
& \shortstack{\textbf{W2 Information Retrieval}\\Queries / run}
& \shortstack{\textbf{W3 Evidence Support}\\Cond. support (\%)$\uparrow$}
& \shortstack{\textbf{W4 Revision Support}\\Cond. support (\%)$\uparrow$} \\
\midrule

Gemini-3.8-flash
& 59.3
& 9.27
& 85.31
& 73.6 \\

Kimi-K3
& 70.7
& 11.94
& 83.79
& 81.8 \\

DeepSeek-v4-pro
& 78.7
& 10.51
& 91.43
& 91.1 \\

GPT-5.6-sol
& 79.9
& 10.90
& \textbf{92.98}
& \textbf{91.2} \\

Grok-4.6
& 80.5
& 11.99
& 89.99
& 83.7 \\

Claude-Opus-5
& 77.4
& 11.69
& 85.07
& 80.0 \\

Qwen3.8-max
& 82.3
& 11.75
& 90.19
& 90.4 \\

\bottomrule
\end{tabular*}
\end{table}

We first establish the main benchmark comparison and assess its robustness to analysis choices. We then compare cross-sport forecasting profiles and use FIELD's diagnostic records to examine trajectory prediction, observable workflow, and temporal updating.

\subsection{Prospective Evaluation and Benchmark Validation}
\label{sec:validation}

Our initial prospective evaluation covers 232 events and seven systems.
Because some scheduled forecasts are missing or invalid and are never
backfilled, the main Forecast Score comparison uses shared valid support
across all seven systems. This shared support spans a union of 226 events,
with the exact event set determined separately across forecast targets and
evaluation conditions (Appendix~\ref{app:analysis_support}). The resulting
ranking is highly concordant with the ranking obtained from each system's own
available forecasts (Spearman $\rho=0.964$), and also with a reference-free
aggregation of within-cell raw-loss ranks ($\rho=0.964$;
Appendix~\ref{app:sensitivity}). It remains unchanged under three alternative facet weightings ($\rho=1.000$)\rev{,} and \rev{an additional event-count-weighted} sport \rev{aggregation likewise preserves the complete seven-system ordering} (\rev{Appendix~\ref{app:sensitivity}). While leave-one-sport exclusions maintain high rank concordance ($\rho=0.857$--$0.964$; Appendix~\ref{app:sensitivity}), the pointwise 95\% bootstrap intervals for all six adjacent-system differences include zero (Table~\ref{tab:adjacent_pairwise_ci}); the leading point estimate therefore summarizes top performance on this cohort while fine-grained rank separations remain close}. Because W3/W4 rely on automated semantic evaluation, we also validate the automated judgments against two independent human references. Weighted agreement is 89.5--90.6\%, while agreement between the two human annotators is $\kappa=.883$ (Appendix~\ref{app:human_validation}).

\subsection{Cross-Sport Benchmark Results and Capability Trends}
\label{sec:benchmark_results}

Table~\ref{tab:field_full_profile} summarizes each system's aggregate and facet-level forecast performance together with its Forecast and Workflow diagnostic profile.

\textbf{Forecasting strength is multidimensional.}
\emph{Gemini} has the highest Overall, Outcome, and Distribution scores, while \emph{Kimi} performs best on Match Trajectory. The diagnostic profiles reveal a different pattern. \emph{DeepSeek} has the lowest R2 top-label ECE, indicating the closest alignment between categorical confidence and empirical accuracy; \emph{Qwen} has the lowest R3 necessary-coherence violation rate, indicating greater consistency between its outcome and score-margin forecasts; and \emph{GPT} shows the largest positive R4 updating gain, corresponding to the greatest average realized-loss improvement from $H_1$ to $H_2$. \emph{GPT} also has the highest conditional W3 and W4 support rates, meaning that, among the evaluated extracted units, its factual claims and stated revision reasons are most often fully supported by prediction-time evidence. These contrasts show that stronger aggregate forecasting performance does not imply uniformly stronger calibration, coherence, updating, or observable information use.

\rev{\textbf{The clearest common pattern is endpoint-heavy reference-relative forecasting.}}
\rev{Under} \rev{FIELD's} \rev{frozen} \rev{sport}--\rev{target} \rev{references}, the Outcome facet score exceeds both Distribution and Match Trajectory \rev{in all 21 model--sport combinations}; within Distribution, Margin also consistently exceeds Total (Table~\ref{tab:cross_sport_profiles}). Because these facet scores \rev{normalize heterogeneous tasks against} target-specific \rev{historical} \rev{baselines}, the pattern indicates \rev{stronger reference-relative} performance for final Outcome \rev{than for} richer score distributions \rev{or} intermediate event states \rev{(Section~\ref{sec:scoring}).} \rev{Holding} \rev{forecasts} \rev{and} \rev{outcomes} \rev{fixed,} \rev{replacing} \rev{the} reference \rev{with competition-matched historical alternatives on the covered original football and basketball subsets preserves the aggregate Outcome-over-Distribution direction, with corroborating evidence from a separate prospective NBA cohort}; \rev{the magnitude of cross-target differences remains reference-dependent (Appendix}~\rev{\ref{app:ref_sensitivity}}). Calibration shows another shared tendency: across all 14 model--setting categorical profiles, top-label accuracy exceeds mean confidence, indicating average underconfidence (Table~\ref{tab:calibration_profiles}).

\subsection{Diagnosing Forecasting Competence Beyond Aggregate Scores}
\label{sec:diagnosis}

Aggregate benchmark scores tell us which forecasts perform better, but leave important aspects of forecasting competence unresolved. We therefore use FIELD's archived prospective records to examine three complementary questions: what characterizes more accurate forecast records at a fixed prediction time; how observable forecasting processes align with or diverge from forecast quality; and how forecasts evolve as the same event approaches.

\begin{figure}[t]
    \centering
    \includegraphics[width=\textwidth]{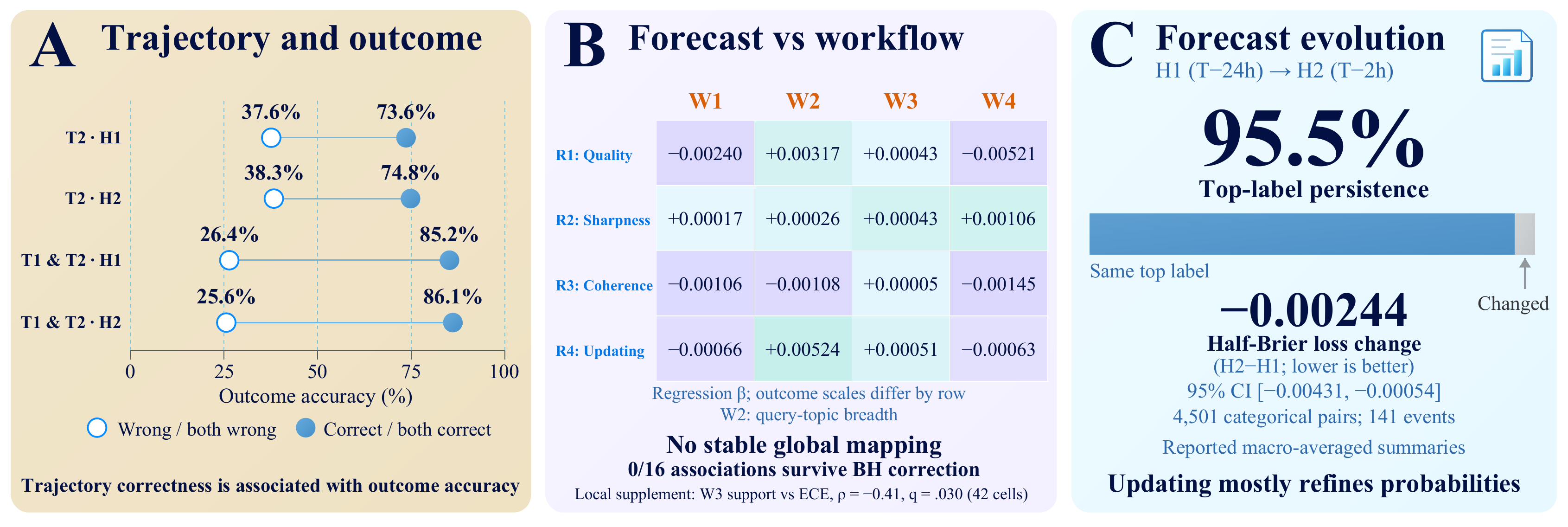}
    \caption{\textbf{Three diagnostic views of forecasting competence.}
    \textbf{A}, more accurate trajectory forecasts are associated with higher Outcome accuracy.
    \textbf{B}, the pre-specified Forecast--Workflow atlas shows no stable global mapping after multiplicity correction, while a separate calibration analysis identifies a local W3--ECE association
that is not stable across sensitivity analyses.
    \textbf{C}, matched forecasts usually retain the same leading category from $H_1$ to $H_2$ while improving probabilistic loss, indicating predominantly probability refinement rather than answer reversal.}
    \label{fig:diagnosis_summary}
\end{figure}

\paragraph{More accurate forecast records show better representations of how the event may unfold.}
Outcome accuracy is about 74\% when the midpoint-state target T2 is correct, versus about 38\% when T2 is wrong. The association persists after controlling for event, model, and setting: a one-standard-deviation improvement in trajectory quality is associated with a 0.17--0.20 increase in Outcome quality, measured as negative reference-normalized loss. Observable search behavior provides complementary evidence. At $H_2$, systems with the strongest Outcome forecasts within an event more often query midpoint states and first-scoring events than other systems forecasting the same event, with no detected increase in total query count. Thus, stronger records combine more accurate trajectory predictions with, in some settings, greater attention to the event's unfolding dynamics (Tables~\ref{tab:trajectory_regressions}--\ref{tab:winner_behavior}). \rev{Across the eligible BASE analyses within an independent 62-event prospective cohort, trajectory quality was again positively associated with Outcome quality (Appendix~\ref{app:new_cohort_62}), confirming that this observational link recurs across distinct event cohorts.}

\textbf{Forecast quality and observable workflow are complementary, not interchangeable.}
None of the 16 pre-specified R1--R4 $\times$ W1--W4 associations survives Benjamini--Hochberg correction at 5\%, leaving no stable global mapping within the tested atlas \rev{(Appendix~\ref{app:cross_view_atlas})}. \rev{Two follow-up audits clarify this non-detection: an event-clustered simulation quantifies the detectable effect scale under the observed support and multiplicity procedure (Appendix~\ref{app:detection_power}), while an independent 80-record, two-annotator W4 audit achieves 94.5\% human--human agreement on fixed extracted spans and shifts the weighted mean W4 by only $+0.89$ percentage points when confirmed omissions are incorporated} across \rev{72 denominator-comparable records} (\rev{Appendix~\ref{app:w4_audit_new}})\rev{, indicating that extraction omissions in the sampled frame do not materially alter aggregate revision-support patterns}. Archived cases further show \rev{mismatches in} both \rev{directions}: stronger measured workflow signals can accompany weaker forecasts, and stronger forecasts can arise with weaker measured workflow signals (Table~\ref{tab:cross_view_mismatch_cases}). Observable workflow can therefore inform but not replace direct forecast evaluation, supporting FIELD's two-view design.

\paragraph{Later forecasts mainly refine an existing belief as search behavior narrows.}
From $H_1$ to $H_2$, the macro-averaged top-label persistence is 95.5\% across matched categorical forecasts, yet half-Brier loss improves by 0.00244 (95\% CI [0.00054, 0.00431]). Updating therefore occurs mainly through probability refinement rather than answer reversal. Search behavior changes at the same time: Controlled $H_2$ forecasts issue queries spanning roughly 1.5 fewer topic families, with broad history, standings, and form queries receding while market-, venue/weather-, and official-source-oriented queries become relatively more prominent. Later forecasting therefore combines a narrower search regime with refinement of an already formed belief.

\section{Outlook and Discussion}
\label{sec:discussion}

\subsection{Implications for Sports-Forecasting Systems}
\label{sec:implications}

FIELD's benchmark and diagnostic analyses offer three practical insights for the forecasting community. \rev{\textbf{Model the path, not only the endpoint.}
Under FIELD's frozen references}, \rev{Outcome achieves the
highest reference-relative score across all 21 original
model--sport profiles. Across the original evaluation and
subsequent prospective cohort, higher} trajectory \rev{quality
repeatedly accompanies better Outcome forecasts. These
findings motivate richer score-distribution and intermediate-state
representations}, \rev{both as diagnostic targets and as promising
directions for forecasting-system design (\S\ref{sec:step})}. \textbf{Separate information acquisition from probabilistic judgment.} Observable workflow provides useful local signals but is not a stable surrogate for forecast quality, so evidence acquisition and probability assignment should be treated as distinct capabilities. \textbf{Treat repeated forecasts as belief updates.} Later forecasts usually preserve
the leading category while refining probabilities, motivating explicit
belief-state carryover as a design hypothesis for repeated forecasting.

\subsection{Exploratory Prospective \rev{Intervention Studies}}
\label{sec:step}

We prospectively probe these insights \rev{through} structured forecasting \rev{procedures} that \rev{leave underlying model weights and retrieval budgets unchanged (Table~\ref{tab:prospective_interventions}). First, \textbf{STEP}} operationalizes State/Trajectory modeling \rev{(S)}, Evidence-to-Probability projection \rev{(EP)}, and Transition-aware updating \rev{(T): at $H_1$, it represents how the event may unfold and connects evidence to forecast probabilities; at $H_2$, it revisits earlier premises using newly available information. Evaluated against unchanged BASE} on 68 \rev{newly registered} events \rev{(}Appendix~\ref{app:intervention}\rev{), 28 of} 59 events with complete exploratory gains \rev{show} positive mean effects \rev{(}20 \rev{improving} for at least four of six models \rev{across} all three sports, \rev{and} 20/28 \rev{remaining} positive at both horizons\rev{), while} the pre-specified \rev{overall} STEP--BASE effect is $-0.57$ Forecast Score points (95\% CI $[-1.40,0.28]$).

\rev{Second,} on \rev{an independent 62-event prospective cohort}, \rev{we probe the contribution of trajectory-focused instructions by comparing unchanged \textbf{BASE} against \textbf{TRAJ} (which applies only component S to represent plausible trajectories before scoring, without EP or T) and full \textbf{STEP} across the six-model panel (Appendix~\ref{app:new_cohort_62})}. \rev{In a strict-common-support pooled summary across 7,232 target positions, point estimates favor both structured variants ($\text{TRAJ}-\text{BASE}=+0.17$, 95\% CI $[-0.91,1.31]$; $\text{STEP}-\text{BASE}=+0.56$, $[-0.52,1.71]$), with paired intervals spanning zero. Third, a separately designed 33-event matched two-stage exploration tests an explicit commitment protocol under frozen retrieval evidence: \textbf{PROCESS} requires Stage~1 to submit and lock $T1$/$T2$ probabilities and primary/alternative trajectories before Stage~2 submits the final forecast, whereas \textbf{GENERAL} uses an unconstrained Stage~1 memo (Appendix~\ref{app:two_stage_33}). PROCESS yields a favorable point-estimate reduction
in Outcome half-Brier loss ($+0.00316$, 95\% CI $[-0.00446,0.01126]$). Together, these} prospective \rev{studies demonstrate how} FIELD \rev{turns diagnostic findings into testable workflow designs and accumulates empirical evidence on when structured procedures help}.

\begin{revblock}
\begin{table}[t]
\color{black}
\caption{\textbf{Prospective five-target Forecast Score contrasts across intervention cohorts.}
Each row reports the paired six-model panel difference against unchanged BASE on strict common valid support with 95\% sport-stratified event-cluster bootstrap intervals. Cohorts are separate prospective event sets; positive values favor the structured procedure. The original study uses equal sport weights, whereas the 62-event pooled analysis uses event-count-proportional sport weights (22/62, 20/62, 20/62) and is reported as a supplementary cross-execution summary.}
\label{tab:prospective_interventions}
\centering
\small
\setlength{\tabcolsep}{5pt}
\begin{revtablefit}
\begin{tabular}{@{}lrrl@{}}
\toprule
\textbf{Prospective study} & \textbf{Events} & \textbf{$\Delta$ Forecast Score} & \textbf{95\% CI} \\
\midrule
Original STEP vs.\ BASE & 68 & $-0.57$ & $[-1.40, +0.28]$ \\
New cohort TRAJ vs.\ BASE & 62 & $+0.17$ & $[-0.91, +1.31]$ \\
New cohort STEP vs.\ BASE & 62 & $+0.56$ & $[-0.52, +1.71]$ \\
\bottomrule
\end{tabular}
\end{revtablefit}
\end{table}
\end{revblock}

\subsection{Limitations and Future Directions}
\label{sec:limitations}

FIELD currently covers three sports, so observed patterns may not transfer
directly to other sports or forecasting domains. As an as-run prospective
benchmark, deployments can differ in provider availability, exposed tools,
and delivery. Shared support improves comparability, but missing forecasts may
still limit representativeness. Historical references normalize scores rather than serve as competitive
forecasting baselines; future versions can add time-aligned
market or statistical baselines. Workflow analyses are limited to observable,
successfully extracted artifacts; for W4, the owner audit further indicates
incomplete extraction coverage (Appendix~\ref{app:human_validation}). \rev{\emph{We therefore view FIELD as a continuing prospective benchmark whose successive cohorts can sharpen model comparisons, test which diagnostic patterns recur, and accumulate evidence on when forecasting strategies are effective.}}

\section{Conclusion}

We introduced \textbf{FIELD}, a prospective cross-sport benchmark for evaluating language-model forecasts and observable forecasting processes. Across football, basketball, and baseball, FIELD reveals multidimensional forecast quality and complementary structure across forecast outcomes, observable workflow, and temporal updating. We distill these findings into practical insights for future forecasting systems and probe them prospectively through STEP; the intervention produces recurring positive responses on a subset of events, without establishing an average benefit. These mixed results highlight both what FIELD can already reveal and the open questions that require continued prospective evidence. FIELD therefore provides a shared framework for comparison, diagnosis, and cumulative study across future events, systems, and interventions.

\subsection*{AI use statement}
We used generative AI tools to assist with literature and source discovery, research ideation and analysis workflows, software development, and drafting and polishing portions of the manuscript. All experimental designs, evaluation protocols, data processing procedures, statistical analyses, numerical results, and scientific claims were reviewed and verified by the authors. AI-generated outputs were not treated as ground truth. The authors take full responsibility for the content of the paper.

\subsection*{Ethics statement}
FIELD is designed as a research benchmark for evaluating language-model forecasting, not as betting or financial advice. The study uses scheduled sporting events, publicly observable pre-event information, and public match outcomes. Forecasting outputs are analyzed for model evaluation and should not be interpreted as recommendations to wager or make financial decisions. Where retrieved third-party material is subject to copyright, access, or redistribution restrictions, the reproducibility record preserves provenance and integrity information without assuming that the underlying page can be republished.

The human-validation stage asked two annotators to evaluate model-generated claim or revision units against archived prediction-time evidence. Human labels were used only to validate the automated semantic evaluator and did not retroactively alter forecast submissions or select favorable model results. Annotator identities and restricted admin-side materials are kept out of the public evidence release; paper-facing analyses use aggregate statistics and de-identified validation artifacts. The validation record also preserves its documented limits, including the post-inspection dual-reference amendment and the absence of a separate attestation about annotators' use of outside tools or exposure to admin-side answers.

\subsection*{Reproducibility statement}
FIELD is governed by prospective registries, time-stamped forecast records, target-level truth rules, a fixed historical reference, explicit analysis populations, and versioned analysis outputs. The authors retain the broader prospective research archive, including provider-dependent execution records and restricted third-party material where redistribution is not permitted. The accompanying portable evidence package is a processed-input, bounded offline replay package: it contains the scoring and analysis implementations, processed truth/reference inputs, result tables, source mappings, and validation artifacts needed to audit the reported analyses, but it does not claim to reproduce every original provider response or third-party web capture.

After publication, we intend to release the author-generated benchmark specifications, registries, prompts where redistributable, scoring and analysis code, processed result tables, and de-identified validation artifacts supporting the paper. Third-party or provider-originated material will be redistributed only where permitted; otherwise the release will preserve provenance pointers, integrity information, and derived auditable artifacts. Exact regeneration of live provider outputs may be affected by provider availability or model updates, so deterministic offline recomputation is distinguished from provider-dependent prospective execution.

\bibliography{iclr2027_conference}

@article{brier1950,
  title   = {Verification of Forecasts Expressed in Terms of Probability},
  author  = {Brier, Glenn W.},
  journal = {Monthly Weather Review},
  year    = {1950}
}

@article{bracher2021wis,
  title   = {Evaluating Epidemic Forecasts in an Interval Format},
  author  = {Bracher, Johannes and Ray, Evan L. and Gneiting, Tilmann and Reich, Nicholas G.},
  journal = {PLoS Computational Biology},
  year    = {2021}
}

@article{gneiting2007proper,
  title   = {Strictly Proper Scoring Rules, Prediction, and Estimation},
  author  = {Gneiting, Tilmann and Raftery, Adrian E.},
  journal = {Journal of the American Statistical Association},
  year    = {2007}
}

@inproceedings{halawi2024forecasting,
  title     = {Approaching Human-Level Forecasting with Language Models},
  author    = {Halawi, Danny and Zhang, Fred and Chen, Yueh-Han and Steinhardt, Jacob},
  booktitle = {Advances in Neural Information Processing Systems},
  year      = {2024}
}

@inproceedings{karger2025forecastbench,
  title     = {{ForecastBench}: A Dynamic Benchmark of {AI} Forecasting Capabilities},
  author    = {Karger, Ezra and Bastani, Houtan and Chen, Yueh-Han and Jacobs, Zachary and Halawi, Danny and Zhang, Fred and Tetlock, Philip E.},
  booktitle = {International Conference on Learning Representations},
  year      = {2025}
}

@inproceedings{paleka2026pitfalls,
  title     = {Pitfalls in Evaluating Language Model Forecasters},
  author    = {Paleka, Daniel and Goel, Shashwat and Geiping, Jonas and Tram{\`e}r, Florian},
  booktitle = {International Conference on Learning Representations},
  year      = {2026}
}

@inproceedings{paleka2025consistency,
  title     = {Consistency Checks for Language Model Forecasters},
  author    = {Paleka, Daniel and Sudhir, Abhimanyu Pallavi and Alvarez, Alejandro and Bhat, Vineeth and Shen, Adam and Wang, Evan and Tram{\`e}r, Florian},
  booktitle = {International Conference on Learning Representations},
  year      = {2025}
}

@article{lanham2023faithfulness,
  title         = {Measuring Faithfulness in Chain-of-Thought Reasoning},
  author        = {Lanham, Tamera and Chen, Anna and Radhakrishnan, Ansh and Steiner, Benoit and Denison, Carson and Hernandez, Danny and Li, Dustin and Durmus, Esin and Hubinger, Evan and others},
  journal={arXiv},
  year          = {2023}
}

@article{ye2024mirai,
  title         = {{MIRAI}: Evaluating {LLM} Agents for Event Forecasting},
  author        = {Ye, Chenchen and Hu, Ziniu and Deng, Yihe and Huang, Zijie and Ma, Mingyu Derek and Zhu, Yanqiao and Wang, Wei},
  journal={arXiv},
  year          = {2024}
}

@inproceedings{liu2026futurex,
  title     = {{FutureX}: An Advanced Live Benchmark for {LLM} Agents in Future Prediction},
  author    = {Zeng, Zhiyuan and Liu, Jiashuo and Chen, Siyuan and He, Tianci
               and Liao, Yali and Tian, Yixiao and Wang, Jinpeng and Wang, Zaiyuan
               and Yang, Yang and Yin, Lingyue and Yin, Mingren and Zhu, Zhenwei
               and others},
  booktitle = {International Conference on Learning Representations},
  year      = {2026}
}

@inproceedings{yang2026prophet,
  title     = {{LLM-as-a-Prophet}: Understanding Predictive Intelligence with Prophet Arena},
  author    = {Yang, Qingchuan and Mahns, Simon and Li, Sida and Gu, Anri and Wu, Jibang and Xu, Haifeng},
  booktitle = {International Conference on Learning Representations},
  year      = {2026}
}

@article{yuan2026evolvecast,
  title         = {Do Language Models Update their Forecasts with New Information?},
  author        = {Yuan, Zhangdie and Ding, Zifeng and Vlachos, Andreas},
  journal={arXiv},
  year          = {2026}
}

@inproceedings{jin2021forecastqa,
  title     = {{ForecastQA}: A Question Answering Challenge for Event Forecasting with Temporal Text Data},
  author    = {Jin, Woojeong and Khanna, Rahul and Kim, Suji and Lee, Dong-Ho and Morstatter, Fred and Galstyan, Aram and Ren, Xiang},
  booktitle = {Proceedings of the 59th Annual Meeting of the Association for Computational Linguistics and the 11th International Joint Conference on Natural Language Processing},
  year      = {2021}
}

@inproceedings{zou2022autocast,
  title     = {Forecasting Future World Events with Neural Networks},
  author    = {Zou, Andy and Xiao, Tristan and Jia, Ryan and Kwon, Joe and Mazeika, Mantas and Li, Richard and Song, Dawn and Steinhardt, Jacob and Evans, Owain and Hendrycks, Dan},
  booktitle = {Advances in Neural Information Processing Systems},
  year      = {2022}
}

@inproceedings{dai2025dailyoracle,
  title     = {Are {LLM}s Prescient? A Continuous Evaluation Using Daily News as the Oracle},
  author    = {Dai, Hui and Teehan, Ryan and Ren, Mengye},
  booktitle = {Proceedings of the 42nd International Conference on Machine Learning},
  year      = {2025}
}

@article{wildman2025btf,
  title         = {Bench to the Future: A Pastcasting Benchmark for Forecasting Agents},
  author        = {Wildman, Jack and Bosse, Nikos I. and Hnyk, Daniel and M{\"u}hlbacher, Peter and Hambly, Finn and Evans, Jon and Schwarz, Dan and Phillips, Lawrence},
  journal={arXiv},
  year          = {2025}
}

@article{spann2009sports,
  title   = {Sports Forecasting: A Comparison of the Forecast Accuracy of Prediction Markets, Betting Odds and Tipsters},
  author  = {Spann, Martin and Skiera, Bernd},
  journal = {Journal of Forecasting},
  year    = {2009}
}

@article{wunderlich2020betting,
  title   = {Are Betting Returns a Useful Measure of Accuracy in (Sports) Forecasting?},
  author  = {Wunderlich, Fabian and Memmert, Daniel},
  journal = {International Journal of Forecasting},
  year    = {2020}
}

@article{schroeder2026llmsoccerarena,
  title         = {{LLM-SoccerArena}: Benchmarking {LLM}s on Real-World Predictions in Sports},
  author        = {Schr{\"o}der, Jonas and Schweisthal, Jonas and M{\"u}ller, Oliver and Weinmann, Markus and Feuerriegel, Stefan},
  journal={arXiv},
  year          = {2026}
}

@article{wang2026worldcuparena,
  title         = {{WorldCupArena}: Fine-Grained Evaluation of Language Models and Deep-Research Agents on Football Forecasting},
  author        = {Wang, Zhaokai and Gui, Tianlin and Rao, Jiayuan and Di, Shangzhe and Tang, Yihong and Liang, Dingli},
  journal={arXiv},
  year          = {2026}
}

@article{ding2026wcagents,
  title         = {{FIFA World Cup 2026 as a Contamination-Free Benchmark for LLM Forecasting Agents: Four Models, a Bookmaker, and 104 Matches}},
  author        = {Ding, Jiacheng and Guo, Cong and Xu, Jason},
  journal={arXiv},
  year          = {2026}
}

@article{shianifar2026aiworldcup,
  title         = {{AI World Cup 2026: Benchmarking Large Language Models for End-to-End Football Tournament Prediction}},
  author        = {Shianifar, Jonaid and Faiud, Iias},
  journal={arXiv},
  year          = {2026}
}

@inproceedings{xia2025sportu,
  title     = {{SPORTU}: A Comprehensive Sports Understanding Benchmark for Multimodal Large Language Models},
  author    = {Xia, Haotian and Yang, Zhengbang and Zou, Junbo and Tracy, Rhys and Wang, Yuqing and Lu, Chi and Lai, Christopher and He, Yanjun and Shao, Xun and Xie, Zhuoqing and Wang, Yuan-fang and Shen, Weining and Chen, Hanjie},
  booktitle = {International Conference on Learning Representations},
  year      = {2025}
}

@inproceedings{xia2026sportr,
  title     = {{SportR}: A Benchmark for Multimodal Large Language Model Reasoning in Sports},
  author    = {Xia, Haotian and Ge, Haonan and Zou, Junbo and Choi, Hyun Woo and Zhang, Xuebin and Suradja, Danny and Rui, Botao and Tran, Ethan and Jin, Wendy and Ye, Zhen and Lin, Xiyang and Lai, Christopher and Zhang, Shengjie and Miao, Junwen and Chen, Shichao and Tracy, Rhys and Ordonez, Vicente and Shen, Weining and Chen, Hanjie},
  booktitle = {International Conference on Learning Representations},
  year      = {2026}
}

@article{liptay2026btf2,
  title         = {Evaluating Strategic Reasoning in Forecasting Agents},
  author        = {Liptay, Tom and Schwarz, Dan and Poyiadzi, Rafael and Wildman, Jack and Bosse, Nikos I.},
  journal={arXiv},
  year          = {2026},

}

@article{chi2026worldreasoner,
  title         = {{WorldReasoner}: Evaluating Whether Language Model Agents Forecast Events with Valid Reasoning},
  author        = {Chi, Yizhou and Chamoun, Eric and Ding, Zifeng and Vlachos, Andreas},
  journal = {arXiv},
  year          = {2026}
}

@inproceedings{min2023factscore,
  title     = {{FActScore}: Fine-Grained Atomic Evaluation of Factual Precision in Long Form Text Generation},
  author    = {Min, Sewon and Krishna, Kalpesh and Lyu, Xinxi and Lewis, Mike and Yih, Wen-tau and Koh, Pang Wei and Iyyer, Mohit and Zettlemoyer, Luke and Hajishirzi, Hannaneh},
  booktitle = {Proceedings of the 2023 Conference on Empirical Methods in Natural Language Processing},
  year      = {2023}
}

@inproceedings{gao2023alce,
  title     = {Enabling Large Language Models to Generate Text with Citations},
  author    = {Gao, Tianyu and Yen, Howard and Yu, Jiatong and Chen, Danqi},
  booktitle = {Proceedings of the 2023 Conference on Empirical Methods in Natural Language Processing},
  year      = {2023}
}

@article{miromind2026miroflow,
  title   = {{MiroFlow}: Towards High-Performance and Robust Open-Source Agent Framework for General Deep Research Tasks},
  author  = {Su, Shiqian and Xing, Sen and Dong, Xuan and Zhong, Muyan and Wang, Bin and Zhu, Xizhou and Chen, Yuntao and Wang, Wenhai and Deng, Yue and Zhu, Pengxiang and Liu, Ziyuan and Li, Tiantong and Yu, Jiaheng and Chen, Zhe and Bing, Lidong and Dai, Jifeng},
  journal={arXiv},
  year    = {2026}
}

@article{lopezlira2026chatgptstock,
  title   = {Can {ChatGPT} Forecast Stock Price Movements? Return Predictability and Large Language Models},
  author  = {Lopez-Lira, Alejandro and Tang, Yuehua},
  journal = {Journal of Financial Economics},
  year    = {2026}
}

@misc{metaculusForecastingTools,
  author       = {{Metaculus}},
  title        = {Forecasting Tools: A Framework for Building {AI} Forecasting Bots},
  year         = {2026},
  howpublished = {\url{https://github.com/Metaculus/forecasting-tools}},
}

@article{murphy1988skillscores,
  title   = {Skill Scores Based on the Mean Square Error and Their Relationships to the Correlation Coefficient},
  author  = {Murphy, Allan H.},
  journal = {Monthly Weather Review},
  year    = {1988}
}

@book{wilks2011statistical,
  title={Statistical methods in the atmospheric sciences},
  author={Wilks, Daniel S},
  year={2011},
  publisher={Academic press}
}
\bibliographystyle{iclr2027_conference}

\appendix
\clearpage

\section{Detailed Experimental Protocols}
\label{app:protocols}

\subsection{Prospective registration and timing}

Each FIELD event is registered before forecasting with a fixed event
identity, sport, participant ordering, scheduled start time, terminal
resolution phase, and sport-specific category spaces for the five forecast
targets. For an event scheduled at time $T$, FIELD collects forecasts at
\[
H_1=T-24\mathrm{h},
\qquad
H_2=T-2\mathrm{h}.
\]
Each nominal horizon opens a 30-minute execution window. Public information
retrieved during that window may be used, but the final submitted forecast
must be received before the window closes. FIELD never regenerates,
backfills, or replaces a forecast after its deadline.

The registry stores scheduled times in UTC together with the source-local
representation and timezone provenance used for conversion. If an official
schedule changes, the event follows the frozen rescheduling policy described
in Appendix~\ref{app:truth}. 
Available execution timestamps and archive pointers support temporal auditing; a separate Primary finalization timestamp was not recorded.

The seven evaluated systems are GPT-5.6-sol, Claude-Opus-5,
Gemini-3.8-flash, Grok-4.6, Qwen3.8-max, DeepSeek-v4-pro, and Kimi-K3.

Each is evaluated under both Native and Controlled settings. System names denote archived deployment identifiers, not independently verified immutable checkpoints. The supplement records requested and returned identifiers, route variants, and available budgets in its execution tables.

\subsection{Native forecasting}

The \textbf{Native} setting evaluates each provider's end-to-end deployed
system, including native information-access capabilities when they are
exposed by that deployment. FIELD supplies the forecasting task and records
the returned system output, but does not replace provider-native retrieval
with the Controlled retrieval stack.

Providers differ in which search, citation, and tool-use artifacts they
expose. FIELD records only externally visible material and never reconstructs
opaque internal state or private reasoning. Provider-specific transport or
continuation recovery is permitted only inside the original execution window
and may not alter an already submitted forecast or create a post-deadline
replacement.

\subsection{Controlled forecasting}

The \textbf{Controlled} setting places each model backbone in the same
external forecasting harness. The interaction follows

\[
\textit{plan}
\rightarrow
\textit{initial retrieval}
\rightarrow
\textit{source selection}
\rightarrow
\textit{follow-up retrieval}
\rightarrow
\textit{final forecast}.
\]

The planning stage may request at most eight initial search queries.
After observing the returned search results, the model may open at most
eight retrieved sources and issue at most four follow-up searches.
Retrieved content is bounded to 6,000 visible characters per page and
72,000 visible characters in total; up to 12,000 characters of prior
interaction history are retained in the bounded model context.

The harness executes authorized retrieval actions, assigns source
identifiers, enforces budgets and deadlines, archives delivered observations,
and applies the same frozen filtering rules for all model backbones. The
model remains responsible for deciding what to search, which sources to
inspect, how to use the evidence, and what probabilities and quantiles to
submit. Retrieval budgets are not reset by retries or batching.

\subsection{Sequential forecasting across horizons}

The protocol defines the two horizons as a sequential forecasting trajectory
rather than two independent prediction attempts. When delivery is verified,
the $H_2$ context may include the model's accepted $H_1$ forecast together
with archived material that was actually carried forward from the earlier
run; previously delivered evidence is not re-fetched from the later web
state. Realized execution is checked from the archived lineage rather than
assumed from the nominal protocol.

The model may then seek additional information and submit a new five-target
forecast. A valid $H_2$ forecast remains independently scoreable if $H_1$ is
unavailable. Primary R4 is computed on the frozen matched numerical
$H_1$--$H_2$ as-run support; membership in that numerical pair set does not
by itself certify delivery of carried $H_1$ context. W4 requires
lineage-verified delivered $H_1$ context, and the STEP R4 manipulation check
likewise uses verified delivered own-arm $H_1\!\rightarrow H_2$ lineages.

\subsection{Archiving and lossless parsing}

Raw provider responses are preserved before parsing. FIELD permits only
deterministic, content-preserving normalization required to recover a unique
submitted payload, such as removing an unambiguous presentation wrapper.
Both raw and normalized forms are retained.

Forecast parsing never uses another language model to repair numerical
predictions, select among semantically different candidate answers,
renormalize probability vectors, sort crossing quantiles, clip values, or
impute missing targets. A forecast therefore enters evaluation only through
the values that were actually submitted.

\section{Truth Resolution and Cross-Sport Target Definitions}
\label{app:truth}

\subsection{Official-first, target-level truth resolution}

FIELD follows an \textbf{official-first, auditable multi-source fallback}
policy. Whenever a governing competition, league, federation, official
statistics feed, official play-by-play, box score, gamebook, or official
post-event report unambiguously resolves a target, that authoritative record
is sufficient.

If an authoritative post-event source is unavailable or insufficient for a
particular target, FIELD permits fallback resolution when at least two
reasonably independent and reliable evidence families corroborate the same
target value. These may include reputable professional sports databases,
major sports or news organizations, or official club reports. Multiple URLs
that clearly derive from the same upstream record are not counted as
independent corroboration.

Truth is resolved \emph{target by target}. An event may therefore have
resolved Outcome, Margin, and Total values while $T1$ or $T2$ remains
unresolved. Unresolved targets are never inferred from nearby game states or
from the final score. In particular, FIELD does not infer a halftime state
from the final score, infer a first-scoring side from the winner, or use model
predictions to reconstruct truth.

The registry fixes \texttt{side\_a}, \texttt{side\_b}, competition identity,
and event orientation before forecasting. All truth values are resolved
against that frozen orientation. Later corrections are recorded
append-only rather than silently overwriting the provenance of the original
resolution.

\subsection{Outcome and final-score targets}

Let $S_a$ and $S_b$ denote the official final scores of the two registered
sides at the event's frozen terminal resolution phase. FIELD defines
\begin{align}
\mathrm{Margin} &= S_a-S_b, \\
\mathrm{Total}  &= S_a+S_b.
\end{align}

Football resolves at the end of regulation including stoppage time.
Basketball includes officially played overtime, and baseball includes extra
innings through the official final.

Outcome is
\[
\{\texttt{side\_a},\texttt{draw},\texttt{side\_b}\}
\]
for football and
\[
\{\texttt{side\_a},\texttt{side\_b}\}
\]
for basketball and baseball.

\subsection{Match-Trajectory targets}

The Match-Trajectory facet contains exactly two targets.

\paragraph{$T1$: first scoring side.}
For football, $T1$ is the side credited with the first official goal; a
completed scoreless match resolves to \texttt{no\_score}. For basketball,
$T1$ is the side credited with the first official scoring play. For
baseball, it is the side credited with the first official run. Thus,
\begin{equation}
\mathcal{Y}_{T1}=
\begin{cases}
\{\texttt{side\_a},\texttt{side\_b},\texttt{no\_score}\},
& \text{football},\\
\{\texttt{side\_a},\texttt{side\_b}\},
& \text{basketball/baseball}.
\end{cases}
\end{equation}

\paragraph{$T2$: midpoint state.}
$T2$ is the categorical leader state
\[
\{\texttt{side\_a\_leading},\texttt{tied},
\texttt{side\_b\_leading}\}.
\]
The checkpoint is sport specific: football uses the official halftime
score, basketball uses the end of the second quarter, and baseball uses the
score after five completed innings. If the corresponding midpoint state
cannot be reliably resolved, $T2$ remains unresolved.

\begin{table}[t]
\centering
\small
\caption{\textbf{Frozen truth semantics for the five FIELD targets.}
All values use the pre-registered \texttt{side\_a}/\texttt{side\_b}
orientation.}
\label{tab:truth_targets}
\begin{tabularx}{\textwidth}{P{1.8cm}P{3.0cm}Y}
\toprule
\textbf{Target} & \textbf{Resolved truth type} & \textbf{Truth definition} \\
\midrule
Outcome & Categorical &
Final result at the registered terminal phase; football allows a draw. \\
Margin & Scalar &
Final $S_a-S_b$. \\
Total & Scalar &
Final $S_a+S_b$. \\
T1 & Categorical &
First official scoring side; football additionally allows
\texttt{no\_score}. \\
T2 & Categorical &
Leader/tie state at football halftime, basketball end-Q2, or baseball
after five completed innings. \\
\bottomrule
\end{tabularx}
\end{table}

\subsection{Schedule changes and unresolved events}

An ordinary late physical start does not change the registered forecast
windows when the official scheduled start time itself is unchanged. If an
event is officially rescheduled before forecasting, its future windows are
recomputed mechanically from the corrected scheduled start and the revision
is retained in provenance.

Forecasts already collected for an earlier scheduled time are never
silently transferred to a materially rescheduled event. Cancelled events are
not scored. A suspended contest that later resumes as the same official event
retains its event identity and is resolved from the completed official
record. If the event or an individual target cannot be resolved reliably,
that target remains unresolved rather than being imputed.

\section{Scoring, Analysis Populations, and Statistical Procedures}
\label{app:scoring}

\subsection{Target-level proper losses}

Outcome, $T1$, and $T2$ use normalized Brier loss. For a probability vector
$\mathbf{p}$ and one-hot realized outcome $\mathbf{y}$,
\begin{equation}
L_{\mathrm{Brier}}(\mathbf{p},\mathbf{y})
=
\frac{1}{2}
\sum_{k=1}^{K}(p_k-y_k)^2.
\label{eq:brier_appendix}
\end{equation}

A categorical submission is numerically valid only when every probability lies in $[0,1]$ and $|\sum_k p_k-1|\le10^{-6}$. FIELD does not renormalize invalid submissions. This validity tolerance differs from the $10^{-12}$ threshold for Outcome--Margin coherence violations.

Margin and Total use finite-quantile WIS. Let
\[
q_{.10}\le q_{.25}\le q_{.50}\le q_{.75}\le q_{.90}
\]
denote the submitted quantiles and $y$ the realized scalar value. For a
central interval $[l,u]$ with miscoverage $\alpha$,
\begin{equation}
\mathrm{IS}_{\alpha}(l,u;y)
=
(u-l)
+
\frac{2}{\alpha}(l-y)\mathbb{I}[y<l]
+
\frac{2}{\alpha}(y-u)\mathbb{I}[y>u].
\end{equation}

The finite-quantile WIS is
\begin{equation}
L_{\mathrm{WIS}}
=
\frac{
0.5|y-q_{.50}|
+
0.1\,\mathrm{IS}_{0.2}(q_{.10},q_{.90};y)
+
0.25\,\mathrm{IS}_{0.5}(q_{.25},q_{.75};y)
}{2.5}.
\label{eq:wis_appendix}
\end{equation}

Quantiles must be finite and non-crossing. They are evaluated without
sorting, clipping, rounding, imputation, or semantic repair.

\subsection{Frozen historical reference and reference-relative score}

Because Brier and WIS operate on different numerical scales, every target is
normalized against a frozen historical reference forecast. The reference is
constructed separately for each of the $3\times5=15$ sport--target cells
using only events resolved before
\texttt{2026-09-07T17:00:00Z}. Each frozen cell contains 120 historical
observations. Events from either prospective study never enter this
reference.

The reference is sport--target specific, not competition matched. In particular, the basketball reference comprises 120 WNBA regular-season games, whereas the Primary basketball evaluation contains 7 FIBA Women's World Cup, 8 BBL Pokal, and 3 Basketball Champions League qualification games. Reference and evaluation competition compositions are provided in the supplement.

For categorical targets, the reference forecast is the empirical historical category distribution. For Margin and Total, it uses the empirical $q_{.10}, q_{.25}, q_{.50}, q_{.75}, q_{.90}$ quantiles, following the empirical inverse-CDF (nearest-rank) convention,
$q_\tau=\inf\{x:F_n(x)\ge\tau\}$.

For model $m$, target $d$, and eligible event support $I$, define
\begin{equation}
\mathrm{Score}^{\mathrm{ref}}_{m,d}(I)
=
100\left(
1-
\frac{\sum_{i\in I}L^{\mathrm{model}}_{i,d}}
     {\sum_{i\in I}L^{\mathrm{ref}}_{i,d}}
\right).
\label{eq:reference_score_appendix}
\end{equation}

The model and reference are always evaluated on exactly the same event
support. A value of zero matches the frozen historical reference, positive
values indicate lower aggregate loss, and negative values indicate worse
performance. FIELD does not average per-event relative scores and does not
apply participant-dependent min--max normalization or clipping.

This normalization has the conventional mathematical form of a forecasting
skill score; we use the term \emph{reference-relative score} to avoid
ambiguity with model or agent ``skills'' in the LLM literature.

\begin{table}[t]
\caption{\textbf{Raw predictive losses on the frozen Balanced support.}
Entries report mean raw loss, equally averaged over the four
setting--horizon cells within each sport--target combination. Outcome, T1,
and T2 use Brier loss; Margin and Total use WIS. The Reference row reports
the corresponding frozen historical-reference loss evaluated on the same
cell supports. Lower is better. Values are directly comparable within a
sport--target column, but raw losses should not be compared across targets
with different loss functions or scales. Exact per-cell losses and support
sizes are provided in the supplementary material.}
\label{tab:raw_loss_summary}
\centering
\small
\setlength{\tabcolsep}{5pt}
\renewcommand{\arraystretch}{0.94}
\begin{tabular}{@{}lrrrrr@{}}
\toprule
\textbf{Model} &
\textbf{Outcome} &
\textbf{Margin} &
\textbf{Total} &
\textbf{T1} &
\textbf{T2} \\
\midrule

\multicolumn{6}{@{}l}{\textit{Football}} \\
Gemini   & 0.287 & 0.866 & 0.955 & 0.246 & 0.305 \\
Kimi     & 0.283 & 0.858 & 0.950 & 0.246 & 0.304 \\
DeepSeek & 0.283 & 0.860 & 0.967 & 0.245 & 0.302 \\
GPT      & 0.283 & 0.884 & 0.982 & 0.249 & 0.304 \\
Grok     & 0.286 & 0.889 & 0.983 & 0.247 & 0.307 \\
Claude   & 0.287 & 0.887 & 1.016 & 0.254 & 0.310 \\
Qwen     & 0.291 & 0.876 & 1.001 & 0.254 & 0.313 \\
Reference& 0.326 & 1.066 & 0.983 & 0.267 & 0.334 \\
\addlinespace[2pt]

\multicolumn{6}{@{}l}{\textit{Basketball}} \\
Gemini   & 0.097 & 8.765 & 12.264 & 0.237 & 0.236 \\
Kimi     & 0.120 & 8.847 & 11.979 & 0.216 & 0.245 \\
DeepSeek & 0.134 & 9.366 & 12.251 & 0.217 & 0.259 \\
GPT      & 0.131 & 9.075 & 12.164 & 0.226 & 0.231 \\
Grok     & 0.133 & 8.618 & 12.332 & 0.230 & 0.239 \\
Claude   & 0.134 & 9.787 & 12.562 & 0.244 & 0.246 \\
Qwen     & 0.140 & 10.008 & 13.271 & 0.230 & 0.248 \\
Reference& 0.279 & 13.507 & 13.524 & 0.245 & 0.334 \\
\addlinespace[2pt]

\multicolumn{6}{@{}l}{\textit{Baseball}} \\
Gemini   & 0.229 & 2.452 & 2.875 & 0.245 & 0.301 \\
Kimi     & 0.232 & 2.466 & 2.959 & 0.252 & 0.294 \\
DeepSeek & 0.230 & 2.445 & 2.952 & 0.245 & 0.296 \\
GPT      & 0.234 & 2.494 & 2.865 & 0.245 & 0.304 \\
Grok     & 0.230 & 2.449 & 2.950 & 0.243 & 0.297 \\
Claude   & 0.226 & 2.464 & 3.007 & 0.246 & 0.299 \\
Qwen     & 0.234 & 2.488 & 2.923 & 0.250 & 0.320 \\
Reference& 0.250 & 2.624 & 2.780 & 0.245 & 0.303 \\
\bottomrule
\end{tabular}
\end{table}

\subsection{Hierarchical aggregation}

Aggregation is performed only after target-level reference normalization.
Within each sport--horizon--setting cell,
\begin{align}
\mathrm{RS}_{\mathrm{Outcome}}
&=
\mathrm{RS}_{\mathrm{outcome}},\\
\mathrm{RS}_{\mathrm{Distribution}}
&=
\frac{1}{2}
\left(
\mathrm{RS}_{\mathrm{margin}}
+
\mathrm{RS}_{\mathrm{total}}
\right),\\
\mathrm{RS}_{\mathrm{Trajectory}}
&=
\frac{1}{2}
\left(
\mathrm{RS}_{T1}
+
\mathrm{RS}_{T2}
\right),\\
\mathrm{RS}_{\mathrm{cell}}
&=
\frac{1}{3}
\left(
\mathrm{RS}_{\mathrm{Outcome}}
+
\mathrm{RS}_{\mathrm{Distribution}}
+
\mathrm{RS}_{\mathrm{Trajectory}}
\right).
\end{align}

The two horizons are equally weighted within each sport. Football,
basketball, and baseball then receive equal macro weight regardless of
their raw event counts. Native and Controlled are reported separately, and
the final Forecast Score is
\begin{equation}
\mathrm{ForecastScore}
=
\frac{1}{2}
\left(
\mathrm{Score}_{\mathrm{Native}}
+
\mathrm{Score}_{\mathrm{Controlled}}
\right).
\label{eq:overall_score_appendix}
\end{equation}

R2--R4 and W1--W4 never enter these equations. Equal setting weights define
a balanced benchmark summary rather than equivalent execution environments.
Setting-specific Forecast Scores are reported in Table~\ref{tab:setting_scores}.

\begin{table}[t]
\caption{\textbf{Setting-specific Forecast Scores.}
Native and Controlled scores use the same cell-specific shared-support construction as Table~\ref{tab:field_full_profile}; Overall is their equal-weight average. Setting-specific differences vary in both magnitude and direction across models: Qwen scores higher under Controlled than Native (13.75 vs.\ 9.84), whereas GPT shows the reverse pattern (13.86 vs.\ 15.18).}
\label{tab:setting_scores}
\centering
\small
\setlength{\tabcolsep}{4pt}
\begin{tabular}{lrrr}
\toprule
Model & Native & Controlled & Overall \\
\midrule
Gemini-3.8-flash & 16.62 & 15.60 & 16.11 \\
Kimi-K3 & 14.84 & 16.04 & 15.44 \\
DeepSeek-v4-pro & 14.35 & 14.74 & 14.54 \\
GPT-5.6-sol & 15.18 & 13.86 & 14.52 \\
Grok-4.6 & 14.83 & 14.05 & 14.44 \\
Claude-Opus-5 & 12.23 & 13.56 & 12.90 \\
Qwen3.8-max & 9.84 & 13.75 & 11.80 \\
\bottomrule
\end{tabular}
\end{table}

\subsection{Analysis Populations and Shared Support}
\label{app:analysis_support}

The registered evaluation universe contains 236 prospective events. FIELD
fixes the initial 232-event evaluation population (127 football, 18 basketball, and 87 baseball events) without using model performance;
we retain the name \textbf{Primary} for its archived analysis outputs. An event is
removed from this population only when a required setting--horizon opportunity is
structurally empty for the entire seven-system panel.

Within the Primary analysis, each system is evaluated on its own valid
target-level forecast support with resolved truth. Invalid or missing
forecasts are not assigned fabricated numerical losses; instead they are
excluded from the numerical loss sum and reduce the reported forecast
coverage. In particular, no arbitrary finite sentinel is assigned to an
invalid or missing Distribution forecast.

The main-text Forecast Score comparison uses the frozen
\textbf{availability-balanced analysis}, while the larger Primary analysis is
retained as a sensitivity comparison. For each sport $\times$ setting $\times$
horizon $\times$ target cell, the event support is restricted to the exact
intersection on which all seven systems have valid scoreable forecasts. The
frozen availability-balanced analysis contains 60 target cells, spans the union
of 226 unique events, and contains 3,203 common-support event--cell positions
per model, or 22,421 matched model-target records across the seven systems. The
226-event union is not an event-level complete-case cohort: membership is frozen
separately within each target cell. Pairwise model contrasts use their own exact
pair-specific common valid support.

Across the 232 Primary events there are 6,496 model--setting--event--horizon
run opportunities and 32,480 target opportunities. The archived valid-support
analysis contains 30,546 scored target records and 1,934 null losses. Null losses are retained as
availability observations rather than replaced by failure penalties; valid
targets from partial runs remain usable.

These fixed populations and their existing outputs are accepted for descriptive
as-run comparison, not as an execution-equivalent official leaderboard. Observed
score ordering is not an isolated measure of intrinsic model capability.
Execution strata with supported, differing, or unverified opportunities are
retained without result-based selection; event-support balancing does not remove
this execution heterogeneity.

The diagnostics shown in Table~\ref{tab:field_full_profile} use different denominators.
R2 ECE is aggregated over evaluable categorical cells; R3 pools evaluable
Outcome--Margin runs and counts violations above $10^{-12}$. R4 summarizes
matched numerical temporal support, which alone does not certify shared carried
context. Controlled W1 averages observed plan-topic pursuit within runs before
macro aggregation, whereas W2 reports requested queries per run. Neither the
seven-model Balanced mask nor a single common denominator is imposed on all
these diagnostics.

Workflow observability is independent of numerical forecast validity.
A valid forecast can therefore contribute to R1 even when a Native provider
does not expose enough workflow information for a particular W diagnostic.

\begin{table}[t]
\caption{\textbf{Numerical forecast coverage in the initial evaluation population.} Coverage is scored target records divided by truth-eligible target opportunities in the archived Primary analysis.}
\label{tab:primary_coverage}
\centering
\small
\begin{tabular}{lr}
\toprule
\textbf{Model} & \textbf{Coverage (\%)} \\
\midrule
Gemini-3.8-flash & 83.2 \\
Kimi-K3 & 96.9 \\
GPT-5.6-sol & 95.5 \\
DeepSeek-v4-pro & 92.1 \\
Grok-4.6 & 98.0 \\
Claude-Opus-5 & 94.2 \\
Qwen3.8-max & 98.4 \\
\bottomrule
\end{tabular}
\end{table}

\subsection{Pairwise comparisons and uncertainty}

Direct model--model contrasts use exact pairwise common support. For each
model pair, the score difference is recomputed only on event--target records
for which both systems have valid losses and a valid frozen-reference loss.
The reference is evaluated on that same intersection.

Uncertainty is estimated with 2,000 percentile bootstrap replicates. Events,
rather than individual target rows, are the resampling units, and resampling
is stratified by sport so that all targets, settings, and horizons belonging
to a sampled event move together. The analysis uses the fixed seed
\texttt{20260909}.

For the main Balanced ranking, Table~\ref{tab:adjacent_pairwise_ci} reports
pointwise uncertainty for adjacent systems. All six intervals include zero,
so the current sample does not reliably separate closely matched neighboring
ranks. Ranking stability under alternative analysis choices is assessed
separately in Appendix~\ref{app:sensitivity}. Continued prospective operation
of FIELD will increase event support and sharpen these fine-grained
comparisons over time.

\begin{table}[t]
\caption{\textbf{Adjacent-model uncertainty on the Balanced Forecast Score.}
Differences are computed on the same frozen seven-model shared support as
Table~\ref{tab:field_full_profile}, with the higher-ranked system listed
first. Intervals are pointwise 95\% percentile event-cluster bootstrap
intervals from 2,000 replicates and are not multiplicity-adjusted.}
\label{tab:adjacent_pairwise_ci}
\centering
\small
\setlength{\tabcolsep}{5pt}
\begin{tabular}{@{}lrr@{}}
\toprule
\textbf{Pair} & \textbf{Difference} & \textbf{95\% CI} \\
\midrule
Gemini-3.8-flash $-$ Kimi-K3    & +0.67 & [$-1.01$, +2.63] \\
Kimi-K3 $-$ DeepSeek-v4-pro     & +0.90 & [$-0.99$, +3.33] \\
DeepSeek-v4-pro $-$ GPT-5.6-sol & +0.02 & [$-3.57$, +2.77] \\
GPT-5.6-sol $-$ Grok-4.6        & +0.08 & [$-1.55$, +1.67] \\
Grok-4.6 $-$ Claude-Opus-5      & +1.55 & [$-2.82$, +5.59] \\
Claude-Opus-5 $-$ Qwen3.8-max   & +1.10 & [$-1.88$, +4.90] \\
\bottomrule
\end{tabular}
\end{table}

\subsection{Trajectory Associations and Temporal Updating}

The temporal analysis in Figure~\ref{fig:diagnosis_summary}C compares
forecasts for the same event and categorical target at $H_1$ and $H_2$.
For Outcome, T1, and T2, the exact intersection of the frozen Balanced
supports contains 643 event--setting--target positions. Each position
contributes one $H_1$--$H_2$ pair per system, giving 4,501 model-level pairs
across 141 events. The five-target update composite uses a different support
of 1,491 matched runs from 139 events; the Controlled information-regime
comparison uses 808 matched runs from 120 events.

Top-label persistence and update summaries are macro-averaged over the frozen analysis cells, rather than pooled across all records. The categorical loss change is measured in raw half-Brier loss, not reference-relative score. Intervals use 2,000 sport-stratified event-cluster bootstrap replicates with seed 20260909. The productive-update retrieval screen conditions on the corresponding $H_1$ feature and applies Benjamini--Hochberg correction within the pre-specified family.

The trajectory--Outcome analysis in Figure~\ref{fig:diagnosis_summary}A asks whether more accurate trajectory forecasts accompany better Outcome forecasts. 
For sport $s$, let $\mu^{\mathrm{ref}}_{s,d}$ be the frozen reference mean loss for target $d$ on the Primary truth support. We use $Q_O=-L_O/\mu^{\mathrm{ref}}_{s,O}$ and $Q_T=-\tfrac12(L_{T1}/\mu^{\mathrm{ref}}_{s,T1}+L_{T2}/\mu^{\mathrm{ref}}_{s,T2})$. Larger values indicate better forecasts; binary Outcome correctness is coded as 0/1. Continuous trajectory and behavior predictors are standardized using their population standard deviation (ddof 0), while binary T1/T2 correctness indicators remain 0/1.

The trajectory regressions include event, model, and setting fixed effects. Controlled behavior regressions include event and model fixed effects. Standard errors are clustered by event with the finite-cluster correction $G/(G-1)$, and 95\% intervals use the normal critical value 1.959964. Behavioral tests receive Benjamini--Hochberg correction separately within each horizon $\times$ lens family. These models estimate associations rather than causal effects.

Table~\ref{tab:trajectory_regressions} reports the trajectory regressions.
Separately, Table~\ref{tab:winner_behavior} compares the observable behavior
of the Outcome-best system with that of other systems forecasting the same
event under Controlled $H_2$.

\begin{table}[t]
\caption{\textbf{Trajectory--Outcome quality associations.}
The response is negative reference-normalized Outcome loss and the predictor is trajectory quality standardized by its population standard deviation. Regressions include event, model, and setting fixed effects; intervals use event-clustered standard errors.}
\label{tab:trajectory_regressions}
\centering
\small
\setlength{\tabcolsep}{4pt}
\begin{tabular}{lrrcc}
\toprule
Horizon & Records & Events & $\beta$ per SD & 95\% CI \\
\midrule
$H_1$ & 2,092 & 175 & 0.172 & [0.107, 0.237] \\
$H_2$ & 2,393 & 195 & 0.197 & [0.139, 0.256] \\
\bottomrule
\end{tabular}
\end{table}

\begin{table}[t]
\caption{\textbf{Controlled $H_2$ Outcome-best versus same-event peers.}
Descriptive differences compare the Outcome-best system in each event with the remaining systems forecasting the same event.}
\label{tab:winner_behavior}
\centering
\small
\setlength{\tabcolsep}{4pt}
\begin{tabular}{lrrl}
\toprule
Feature & Groups & Difference & 95\% CI \\
\midrule
Midpoint-state query & 146 & +0.0573 & [0.0060, 0.1109] \\
First-score query & 146 & +0.0508 & [0.0046, 0.1087] \\
Requested queries / run & 146 & -0.2359 & [-0.6280, 0.1005] \\
\bottomrule
\end{tabular}
\end{table}

\subsection{Forecast--Workflow Associations and Case Evidence}
\label{app:cross_view_atlas}

The atlas tests all 16 pairings between R1--R4 and W1--W4. Each pairing uses a fixed measurement of the forecast dimension and a compatible workflow measurement, listed in Table~\ref{tab:q3_primitives}. These measurements are chosen for the association analysis and differ from the model-level summaries in the main table. W1/W2 come from observable Controlled-run traces; W3/W4 come from the final sampled semantic evaluations. 
Each pairing uses its own complete observations, without replacing missing workflow measurements by zero.

For a complete run, R1 is $-\sum_d w_d L_d/\mu^{\mathrm{ref}}_{s,d}$, with $w_O=1/3$ and $w_d=1/6$ for the other four targets. R2 is the mean top-label confidence across Outcome, $T1$, and $T2$, used here as a categorical sharpness proxy rather than ECE. R3 is the negative Outcome--Margin coherence gap, and R4 is the matched $H_2-H_1$ change in the R1 primitive. The reference means follow the trajectory-quality definitions above.

We fit an unweighted fixed-effects regression for each pairing, standardizing the workflow predictor by its population standard deviation. Cross-sectional regressions include event and model fixed effects, and horizon fixed effects except for W4. Temporal regressions relate matched forecast gains to compatible workflow measurements. Standard errors are clustered by event, and the 16 associations form one pre-specified Benjamini--Hochberg family.

For W3/W4, the regressions describe runs or pairs with sampled, adjudicable measurements. They are not inverse-inclusion-probability-weighted population estimates, and their intervals do not include a separate model of semantic-judgment error.

\begin{table}[t]
\caption{\textbf{Frozen primitives used in the cross-view coupling atlas.}
R4 cells are temporal and therefore use change/$H_2$ workflow primitives
rather than purely cross-sectional quantities.}
\label{tab:q3_primitives}
\centering
\small
\begin{tabularx}{\textwidth}{@{}P{1.0cm}P{3.0cm}Y@{}}
\toprule
\textbf{Dim.} & \textbf{Forecast primitive} & \textbf{Workflow primitive(s)} \\
\midrule
R1 & broad forecast quality & W1 pursuit; W2 semantic breadth; final W3/W4 support \\
R2 & categorical sharpness & W1 pursuit; W2 semantic breadth; final W3/W4 support \\
R3 & coherence quality & W1 pursuit; W2 semantic breadth; final W3/W4 support \\
R4 & broad $H_1{\rightarrow}H_2$ gain & $\Delta$W1 pursuit; $\Delta$W2 semantic breadth; $H_2$ W3/W4 support \\
\bottomrule
\end{tabularx}
\end{table}

Table~\ref{tab:full_atlas} reports the complete 16-cell atlas. None of the
associations survives BH correction at $q<.05$. R3--W1, R3--W2, and
R3--W4 have nominal $p<.05$ but each has $q\approx0.25$. We therefore use
the atlas to test for a stable cross-view mapping rather than to declare
local nominal associations as discoveries.

\begin{table}[t]
\caption{\textbf{Complete Forecast--Workflow association atlas.}
Coefficients correspond to the frozen analysis primitives in Table~\ref{tab:q3_primitives}. Workflow predictors are standardized within their eligible support; intervals use event-clustered uncertainty, and $q$ values apply Benjamini--Hochberg correction jointly across all 16 associations.}
\label{tab:full_atlas}
\centering
\footnotesize
\setlength{\tabcolsep}{3pt}
\begin{tabular*}{\textwidth}{@{\extracolsep{\fill}}lrrrlrr@{}}
\toprule
Pair & Records & Events & $\beta$ & 95\% CI & $p$ & $q$ \\
\midrule
R1--W1 & 2137 & 217 & -0.00240 & [-0.00748, +0.00269] & 0.355 & 0.745 \\
R1--W2 & 2318 & 217 & +0.00317 & [-0.00193, +0.00827] & 0.223 & 0.658 \\
R1--W3 & 2179 & 215 & +0.00043 & [-0.00363, +0.00448] & 0.836 & 0.910 \\
R1--W4 & 672 & 167 & -0.00521 & [-0.01403, +0.00361] & 0.247 & 0.658 \\
R2--W1 & 2137 & 217 & +0.00017 & [-0.00147, +0.00181] & 0.838 & 0.910 \\
R2--W2 & 2318 & 217 & +0.00026 & [-0.00126, +0.00178] & 0.738 & 0.910 \\
R2--W3 & 2179 & 215 & +0.00043 & [-0.00093, +0.00179] & 0.537 & 0.910 \\
R2--W4 & 672 & 167 & +0.00106 & [-0.00127, +0.00340] & 0.373 & 0.745 \\
R3--W1 & 2137 & 217 & -0.00106 & [-0.00206, -0.00006] & 0.038 & 0.250 \\
R3--W2 & 2318 & 217 & -0.00108 & [-0.00215, -0.00001] & 0.049 & 0.250 \\
R3--W3 & 2179 & 215 & +0.00005 & [-0.00083, +0.00094] & 0.910 & 0.910 \\
R3--W4 & 672 & 167 & -0.00145 & [-0.00288, -0.00001] & 0.049 & 0.250 \\
R4--W1 & 675 & 120 & -0.00066 & [-0.00658, +0.00526] & 0.828 & 0.910 \\
R4--W2 & 808 & 120 & +0.00524 & [-0.00027, +0.01075] & 0.063 & 0.250 \\
R4--W3 & 772 & 120 & +0.00051 & [-0.00400, +0.00501] & 0.825 & 0.910 \\
R4--W4 & 511 & 118 & -0.00063 & [-0.00823, +0.00696] & 0.870 & 0.910 \\
\bottomrule
\end{tabular*}
\end{table}

Two supplementary analyses are kept separate from the 16-cell atlas. The first asks whether workflow summaries are associated with categorical calibration. It uses Controlled forecasts on frozen Balanced categorical support, with 42 model--sport--horizon cells for W1--W3 and 21 $H_2$ cells for W4. Thus, the observations are cell summaries rather than individual runs. ECE follows the construction in Section~\ref{app:r2}, and the four Spearman correlations form a separate Benjamini--Hochberg family.

W3 evidence support has the strongest original association with ECE ($\rho=-0.407$, $q=.030$; Table~\ref{tab:calibration_correlations}). The dependence checks in Table~\ref{tab:calibration_sensitivity}, however, do not establish its robustness. For W3--ECE, the sport-stratified event-bootstrap 95\% interval is $[-0.551,\,0.062]$, and the exact model-block permutation gives $p=.505$. The correlation remains negative after removing any single model or horizon, but changes sign when Basketball is excluded. We therefore retain it as a local descriptive association rather than a robust cross-view finding. The table reports bootstrap and permutation checks for all four workflow dimensions.

Second, same-event pairwise process-similarity analyses compare planning,
query, opened-domain, and evidence overlap with forecast similarity. The
archived mismatch index provides descriptive examples of alignment and tension
between the two views. Table~\ref{tab:cross_view_mismatch_cases} shows
representative mismatches in both directions: higher forecast quality with
weaker measured workflow signals, and lower forecast quality with stronger
measured workflow signals. These cases are descriptive and are not used to
estimate population prevalence or define the 16-cell association family.

\begin{table}[t]
\caption{\textbf{Illustrative forecast--workflow mismatches from the frozen
case index.}
Cases are descriptive examples selected from the frozen mismatch index and
are not used to estimate prevalence. ``High/low forecast'' follows the
index's R1 broad-quality classification. W1 is topic-pursuit rate and W3 is
conditional evidence support among substantive sampled semantic units;
parentheses report fully supported / substantive sampled units. Registered
start times in UTC uniquely identify the corresponding events.}
\label{tab:cross_view_mismatch_cases}
\centering
\small
\setlength{\tabcolsep}{3pt}
\begin{tabularx}{\textwidth}{@{}P{2.4cm}P{3.2cm}P{2.0cm}YY@{}}
\toprule
\textbf{Direction} &
\textbf{Event / system} &
\textbf{Horizon} &
\textbf{Forecast signal} &
\textbf{Workflow signal} \\
\midrule

Forecast strong,
workflow weak
&
Kreisbau Kirchheim Knights--MHP RIESEN Ludwigsburg\newline
\textit{2026-09-13 13:00 UTC; GPT-5.6-sol}
&
$H_2$
&
High R1 broad quality
&
W1 pursuit $=0.40$; W3 support $=0.00$ (0/1)
\\

Forecast strong,
workflow weak
&
Atlanta Braves--Tampa Bay Rays\newline
\textit{2026-09-08 23:15 UTC; Kimi-K3}
&
$H_2$
&
High R1 broad quality
&
W3 support $=0.00$ (0/1)
\\

Workflow strong,
forecast weak
&
Miami Marlins--New York Mets\newline
\textit{2026-09-09 22:40 UTC; Qwen3.8-max}
&
$H_2$
&
Low R1 broad quality
&
W1 pursuit $=1.00$; W3 support $=1.00$ (3/3)
\\

Workflow strong,
forecast weak
&
Al Khaleej--Al Nassr\newline
\textit{2026-09-12 18:00 UTC; Claude-Opus-5}
&
$H_1$
&
Low R1 broad quality
&
W1 pursuit $=1.00$; W3 support $=1.00$ (6/6)
\\

\bottomrule
\end{tabularx}
\end{table}

\begin{table}[t]
\caption{\textbf{Controlled calibration-cell correlations.}
ECE is computed over eligible Balanced categorical predictions pooled within model--sport--horizon cells. W4 is available only at $H_2$. The four Spearman correlations form a separate Benjamini--Hochberg family from the 16-cell atlas.}
\label{tab:calibration_correlations}
\centering
\small
\setlength{\tabcolsep}{4pt}
\begin{tabular}{lrrrr}
\toprule
Workflow & Cells & $\rho$ & $p$ & $q$ \\
\midrule
W1 & 42 & -0.311 & 0.045 & 0.090 \\
W2 & 42 & -0.203 & 0.197 & 0.263 \\
W3 & 42 & -0.407 & 0.008 & 0.030 \\
W4 & 21 & +0.002 & 0.993 & 0.993 \\
\bottomrule
\end{tabular}
\end{table}

\begin{table}[t]
\caption{\textbf{Dependence sensitivity for workflow--ECE correlations.}
Intervals use 2,000 sport-stratified event-cluster bootstrap replicates.
Block permutation preserves sport/horizon structure while permuting model
identity globally.}
\label{tab:calibration_sensitivity}
\centering
\small
\setlength{\tabcolsep}{6pt}
\begin{tabular}{@{}lrr@{}}
\toprule
\textbf{Workflow} & \textbf{Bootstrap 95\% CI} & \textbf{Block $p$} \\
\midrule
W1 & [$-0.476$, $-0.003$] & .816 \\
W2 & [$-0.471$, $+0.050$] & .936 \\
W3 & [$-0.551$, $+0.062$] & .505 \\
W4 & [$-0.375$, $+0.369$] & .991 \\
\bottomrule
\end{tabular}
\end{table}

\subsection{R2: Calibration and Sharpness}
\label{app:r2}

For categorical targets, top-label confidence is
$c_i=\max_k p_{ik}$, and correctness indicates whether the selected
top category matches the resolved target. Top-category ties in the main R2
summary follow the registered category order. The ECE reported in
Table~\ref{tab:field_full_profile} uses ten equal-width bins,
$[0,.1),\ldots,[.8,.9),[.9,1]$. Within each
model--sport--setting--horizon--target cell,

\[
\mathrm{ECE}
=
\sum_b \frac{n_b}{n}
\left|
\mathrm{acc}_b-\mathrm{conf}_b
\right|,
\]

where $n_b$ is the number of forecasts in bin $b$,
$\mathrm{acc}_b$ is their realized top-label accuracy, and
$\mathrm{conf}_b$ is their mean top-label confidence. The model-level
summary reported in Table~\ref{tab:field_full_profile} macro-averages
these cell-level ECE values and multiplies the result by 100.

The separate cross-view calibration analysis in
Section~\ref{app:cross_view_atlas} instead pools eligible categorical
targets within Controlled model--sport--horizon cells and retains its
frozen right-closed bin convention,
$[0,.1],(.1,.2],\ldots,(.9,1]$; top-category ties follow the serialized
probability-key order used by the frozen implementation.

For Margin and Total, FIELD reports coverage and width for the submitted
central predictive intervals. The 50\% interval is
$[q_{.25},q_{.75}]$ and the 80\% interval is
$[q_{.10},q_{.90}]$. Coverage is the fraction of truth-evaluable
intervals containing the realized value, including endpoints; width is
the upper quantile minus the lower quantile. These diagnostics do not
modify R1 losses.

\subsection{R3: Forecast Consistency}
\label{app:r3}

R3 records numerical validity, quantile ordering, and necessary
cross-target coherence. For Margin quantiles
$\{q_{\tau_j}\}$, a necessary interval for the probability that
\texttt{side\_a} wins is
\begin{align}
\ell &=
\max\left(
\{0\}
\cup
\{1-\tau_j:q_{\tau_j}>0\}
\right),\\
u &=
\min\left(
\{1\}
\cup
\{1-\tau_j:q_{\tau_j}\le0\}
\right).
\end{align}

FIELD records the Outcome--Margin coherence gap
\[
\max\{\ell-p_a,\,0,\,p_a-u\},
\]
and counts a violation only when this gap exceeds $10^{-12}$.
This is a necessary coherence diagnostic, not a reconstructed joint
distribution, and it never repairs or rescales the submitted forecast.

\subsection{R4: Temporal Updating}
\label{app:r4}

For a valid matched $H_1$--$H_2$ target pair,
\begin{equation}
\Delta L_d
=
L_{H_1,d}-L_{H_2,d},
\end{equation}
so positive values indicate lower realized loss at $H_2$.

FIELD reports forecast movement separately from realized improvement.
For complete five-target temporal pairs, the temporal-pair-level normalized
update gain is
\begin{equation}
G_r
=
\frac{1}{3}
\frac{\Delta L_{\mathrm{Outcome}}}
     {\mu^{\mathrm{ref}}_{\mathrm{Outcome}}}
+
\frac{1}{6}
\sum_{d\in\{\mathrm{Margin},\mathrm{Total},T1,T2\}}
\frac{\Delta L_d}{\mu^{\mathrm{ref}}_d},
\label{eq:r4_gain}
\end{equation}
where $\mu^{\mathrm{ref}}_d$ is the frozen reference mean loss for target
$d$ on the corresponding Primary truth support. The model-level R4 summary
reported in the main paper is $100$ times the macro-averaged $G_r$.

A valid $H_2$ forecast without a matched $H_1$ remains eligible for its own
R1 score but does not contribute to an R4 update pair.

\subsection{Ranking Sensitivity and Performance Profiles}
\label{app:sensitivity}

The main aggregation weights are frozen before result analysis. We examine how the model ordering changes with analysis support, facet weights, reference normalization, and sport composition, while retaining the main shared-support comparison.

Changing analysis support from Primary to availability-balanced yields highly concordant rankings (Spearman $\rho=0.964$), with only GPT and DeepSeek exchanging positions.

For facet weighting on the frozen Balanced population, we give the emphasized facet weight 0.50 and each remaining facet weight 0.25. Outcome-heavy, Distribution-heavy, and Trajectory-heavy aggregation all preserve the complete seven-model ordering under equal facet weights (Spearman $\rho=1.000$ in each case).

A reference-free aggregation of within-cell raw-loss ranks also agrees closely with the formal ranking ($\rho=0.964$), with only GPT and Grok exchanging positions.

For sport composition, we omit one sport at a time from the same Balanced population. Relative to the full three-sport ranking, Spearman correlations are 0.857 without Football, 0.857 without Basketball, and 0.964 without Baseball. DeepSeek leads when Basketball is removed; Gemini leads under the other two exclusions. High overall rank concordance therefore coexists with a change in the leading model.

\begin{revblock}
To assess sensitivity to the small basketball sample without discarding any sport, we also reweight the three sports proportionally to their Balanced event union counts (126 football, 18 basketball, and 82 baseball events); this event-count-weighted aggregation preserves the complete seven-system rank ordering (\emph{Gemini} $>$ \emph{Kimi} $>$ \emph{DeepSeek} $>$ \emph{GPT} $>$ \emph{Grok} $>$ \emph{Claude} $>$ \emph{Qwen}). Within Section~\ref{sec:diagnosis}, excluding Basketball
preserves the positive trajectory--Outcome quality
association ($H_1$: $\beta=0.158$, 95\% CI $[0.100,0.217]$;
$H_2$: $\beta=0.166$, 95\% CI $[0.118,0.215]$).
\end{revblock}

\paragraph{Evidence for cross-sport and calibration trends.}
Tables~\ref{tab:cross_sport_profiles} and~\ref{tab:calibration_profiles}
report the complete model-level profiles underlying the 21/21 cross-sport
pattern and the 14/14 calibration pattern summarized in
Section~\ref{sec:benchmark_results}.

\begin{table}[t]
\caption{\textbf{Cross-sport reference-relative score profiles on shared valid support.}
Each row equally averages the two settings and horizons. Outcome exceeds
both Distribution and Trajectory, and Margin exceeds Total, in all 21
model--sport rows.}
\label{tab:cross_sport_profiles}
\centering
\footnotesize
\setlength{\tabcolsep}{3pt}
\begin{tabular*}{\textwidth}{@{\extracolsep{\fill}}llrrrrr@{}}
\toprule
Model & Sport & Outcome & Distrib. & Traj. & Margin & Total \\
\midrule
Gemini-3.8-flash & Football   & 12.27 & 10.79 &  8.20 & 18.76 &  2.82 \\
Gemini-3.8-flash & Basketball & 65.07 & 22.23 & 16.11 & 35.23 &  9.22 \\
Gemini-3.8-flash & Baseball   &  8.54 &  1.56 &  0.23 &  6.52 & -3.41 \\
Kimi-K3          & Football   & 13.24 & 11.37 &  8.33 & 19.41 &  3.33 \\
Kimi-K3          & Basketball & 56.91 & 22.94 & 19.13 & 34.56 & 11.31 \\
Kimi-K3          & Baseball   &  7.29 & -0.22 &  0.02 &  5.95 & -6.39 \\
DeepSeek-v4-pro  & Football   & 13.22 & 10.39 &  8.94 & 19.20 &  1.58 \\
DeepSeek-v4-pro  & Basketball & 52.16 & 19.98 & 16.73 & 30.68 &  9.28 \\
DeepSeek-v4-pro  & Baseball   &  7.93 &  0.35 &  1.19 &  6.79 & -6.10 \\
GPT-5.6-sol      & Football   & 13.50 &  8.53 &  7.82 & 17.01 &  0.05 \\
GPT-5.6-sol      & Basketball & 52.95 & 21.42 & 19.07 & 32.93 &  9.91 \\
GPT-5.6-sol      & Baseball   &  6.53 &  0.93 & -0.08 &  4.91 & -3.04 \\
Grok-4.6         & Football   & 12.29 &  8.26 &  7.81 & 16.58 & -0.05 \\
Grok-4.6         & Basketball & 52.38 & 22.49 & 17.22 & 36.31 &  8.67 \\
Grok-4.6         & Baseball   &  7.94 &  0.27 &  1.31 &  6.59 & -6.05 \\
Claude-Opus-5    & Football   & 12.22 &  6.66 &  6.01 & 16.64 & -3.32 \\
Claude-Opus-5    & Basketball & 51.84 & 17.32 & 13.30 & 27.64 &  6.99 \\
Claude-Opus-5    & Baseball   &  9.43 & -1.06 &  0.35 &  6.06 & -8.19 \\
Qwen3.8-max      & Football   & 10.83 &  7.83 &  5.51 & 17.55 & -1.88 \\
Qwen3.8-max      & Basketball & 49.78 & 13.82 & 15.84 & 25.86 &  1.77 \\
Qwen3.8-max      & Baseball   &  6.30 &  0.04 & -3.79 &  5.13 & -5.06 \\
\bottomrule
\end{tabular*}
\end{table}

\begin{table}[t]
\caption{\textbf{Categorical calibration profiles.}
Entries are percentages and macro-average the eligible
sport--horizon--target cells within each model and setting on Primary
valid-target support. Accuracy exceeds mean confidence in all 14 rows.
ECE is the average of cell-level ECE values.}
\label{tab:calibration_profiles}
\centering
\small
\setlength{\tabcolsep}{3pt}
\begin{tabular*}{\textwidth}{@{\extracolsep{\fill}}llrrr@{}}
\toprule
Model & Setting & Accuracy (\%) & Confidence (\%) & ECE (\%) \\
\midrule
Gemini-3.8-flash & Native     & 63.20 & 57.08 & 12.66 \\
Gemini-3.8-flash & Controlled & 61.56 & 56.51 & 11.49 \\
Kimi-K3          & Native     & 60.97 & 57.66 &  9.66 \\
Kimi-K3          & Controlled & 62.19 & 57.61 & 10.96 \\
DeepSeek-v4-pro  & Native     & 59.56 & 57.44 &  7.83 \\
DeepSeek-v4-pro  & Controlled & 61.47 & 57.35 &  9.02 \\
GPT-5.6-sol      & Native     & 62.63 & 56.91 & 12.10 \\
GPT-5.6-sol      & Controlled & 62.66 & 56.14 & 11.92 \\
Grok-4.6         & Native     & 59.99 & 55.63 &  9.73 \\
Grok-4.6         & Controlled & 62.48 & 55.78 & 11.65 \\
Claude-Opus-5    & Native     & 56.39 & 54.65 & 10.03 \\
Claude-Opus-5    & Controlled & 60.19 & 55.41 & 12.08 \\
Qwen3.8-max      & Native     & 58.13 & 53.79 &  9.20 \\
Qwen3.8-max      & Controlled & 59.97 & 55.22 & 10.97 \\
\bottomrule
\end{tabular*}
\end{table}

\begin{revblock}
\subsection{Competition-Matched Historical Reference Sensitivity}
\label{app:ref_sensitivity}

To examine whether the endpoint-heavy pattern in Section~\ref{sec:benchmark_results} is an artifact of cross-competition reference normalization, we hold all model forecasts and resolved truth fixed and substitute competition-matched historical references where reconstructable (Table~\ref{tab:ref_sensitivity_summary}).

First, across the 48 original-cohort football matches from five major European leagues covered by 2025/26 league-matched historical records (excluding $T1$, which lacks historical ground truth in that source), Outcome maintains a higher point estimate than Distribution ($13.38$ vs.\ $8.88$; paired difference $+4.50$, 95\% CI $[-3.58, +13.66]$), though per-league magnitudes vary and the paired interval spans zero. Second, constructing competition-matched historical references for the 18 original basketball matches yields pooled diagnostic scores of $42.85$ for Outcome, $10.22$ for Distribution, and $17.89$ for Match Trajectory, preserving the Outcome-over-Distribution ordering while reflecting small-sample tournament heterogeneity. Third, on a separate 25-match prospective Live NBA cohort normalized against 1,230 historical NBA games, Outcome exceeds Distribution by $+19.35$ points at $H_1$ (95\% CI $[+8.39, +28.45]$) and $+12.59$ points at $H_2$ ($[+0.80, +23.74]$). On that same Live NBA cohort, all six main paired comparisons against a historical team-strength baseline include zero, reinforcing that historical references serve as fixed normalization scales rather than state-of-the-art competitive forecasters.

\begin{table}[t]
\color{black}
\caption{\textbf{Sensitivity to competition-matched historical references.}
All analyses hold model predictions and resolved outcomes fixed while replacing the frozen reference baseline. The 25-match Live NBA cohort is an independent prospective evaluation set rather than a rescoring of the original 18 basketball matches.}
\label{tab:ref_sensitivity_summary}
\centering
\small
\setlength{\tabcolsep}{4pt}
\begin{revtablefit}
\begin{tabular}{@{}lrrrl@{}}
\toprule
\textbf{Evaluation subset} & \textbf{Events} & \textbf{Outcome} & \textbf{Distrib.} & \textbf{Notes / Paired Outcome$-$Distrib.} \\
\midrule
Original European football (5 leagues) & 48 & 13.38 & 8.88 & $+4.50$ ($[-3.58, +13.66]$); $T1$ unavailable \\
Original basketball (competition-matched) & 18 & 42.85 & 10.22 & Trajectory $= 17.89$; small-sample diagnostic \\
Separate prospective Live NBA ($H_1$) & 25 & --- & --- & Paired diff.\ $+19.35$ ($[+8.39, +28.45]$) \\
Separate prospective Live NBA ($H_2$) & 25 & --- & --- & Paired diff.\ $+12.59$ ($[+0.80, +23.74]$) \\
\bottomrule
\end{tabular}
\end{revtablefit}
\end{table}

\subsection{Conditional Detection Sensitivity for the Forecast--Workflow Atlas}
\label{app:detection_power}

Because none of the 16 pre-specified R1--R4 $\times$ W1--W4 regressions passes Benjamini--Hochberg correction at $q<.05$ (Table~\ref{tab:full_atlas}), we conduct an event-clustered wild-sign simulation under the exact observed support, fixed-effect specification, and joint 16-test multiplicity correction to characterize conditional detection sensitivity. Under a single-signal alternative on the R1--W4 pairing ($672$ records across $167$ events; observed $\beta=-0.00521$, 95\% CI $[-0.01403, +0.00361]$), an injected effect of approximately $0.018$ R1 quality units per standard deviation of W4 achieves roughly $85\%$ detection probability ($84.8\%$ under Bonferroni). This quantifies the effect scale detectable on the present support without implying mathematical proof of independence below that threshold.

\begin{table}[t]
\color{black}
\caption{\textbf{Conditional detection sensitivity across simulated single- and multi-signal scenarios.}
Simulated under the observed support, fixed-effect structure, event-cluster wild-sign resampling, and joint 16-test Benjamini--Hochberg correction (sourced from \texttt{POWER\_GRID\_THRESHOLDS.csv}). Thresholds reflect conditional simulation sensitivity rather than unconditional minimum detectable effects across all possible alternatives.}
\label{tab:power_grid_summary}
\centering
\small
\setlength{\tabcolsep}{5pt}
\begin{revtablefit}
\begin{tabular}{@{}lccc@{}}
\toprule
\textbf{Simulation scenario} & \textbf{Target / Pair} & \textbf{Injected effect threshold} & \textbf{Detection rate (\%)} \\
\midrule
\texttt{group\_R1\_W1\_W4} & $R1$--$W1$ & $0.006482970415445083$ & $80.43$ \\
\texttt{group\_R1\_W1\_W4} & $R1$--$W2$ & $0.006505247337274155$ & $86.87$ \\
\texttt{group\_R1\_W1\_W4} & $R1$--$W3$ & $0.007241513663323427$ & $84.27$ \\
\texttt{group\_R1\_W1\_W4} & $R1$--$W4$ & $0.01575083416594967$ & $83.7$ \\
\texttt{single\_R1\_W4} & $R1$--$W4$ & $0.018000953332513905$ & $85.17$ \\
\bottomrule
\end{tabular}
\end{revtablefit}
\end{table}
\end{revblock}

\section{Workflow Diagnostic Rubrics and Validation}
\label{app:workflow}

\subsection{Observability boundary}

FIELD evaluates only workflow artifacts exposed at the system boundary.
Controlled runs provide public planning text, explicit search queries,
source-opening actions, delivered content, source identifiers, and retrieval
status. Native runs contribute only material that the provider actually
exposes through its interface. Opaque internal tool use and private
reasoning are never reconstructed.

For every extracted workflow unit, FIELD retains the exact public candidate
span and the exact archived evidence material that was visible at prediction
time. An $H_1$ fragment may enter an $H_2$ W4 record only if that literal
archived material was actually carried forward.

\subsection{W1 and W2: Observable Workflow Traces}
\label{app:w12}

W1 \textbf{Information Needs} measures whether publicly stated information needs are followed by observable retrieval actions. The frozen implementation maps declared needs and later actions to a topic vocabulary using lexical matching, then computes pursuit over distinct declared topics within each run. This measures observable follow-through, not the quality of the plan or the success of retrieval; neither need counts nor planning verbosity is scored as planning quality.

W2 \textbf{Information Retrieval} describes exposed retrieval activity: search queries, page opens, delivered pages, source identifiers, outcomes, failures, and truncation. The main table reports requested queries per run. The cross-view analyses use a separate query-topic breadth feature, whose topic system is distinct from the W1 vocabulary. These quantities describe different aspects of retrieval, and larger values are not automatically better.

\subsection{W3 and W4: Sampled Automated Semantic Evidence Evaluation}
\label{app:w34}

W3 \textbf{Evidence Support} evaluates externally checkable factual claims
in the public forecasting record. W4 \textbf{Revision Support} evaluates the
stated factual basis for changing or retaining a forecast from $H_1$ to
$H_2$. W4 may use only evidence literally carried from $H_1$ and evidence
newly observed at $H_2$; it does not evaluate whether the resulting
probability update was numerically beneficial, which belongs to R4.

Candidate spans come from a frozen extraction frame constructed from Gemini
and Luna parser outputs. Subsequent source binding, duplicate resolution,
eligibility filtering, and sampling are deterministic, retaining
prediction-time material with auditable archive provenance.

We evaluate a fixed 30\% stratified sample of the source-verifiable observable \emph{Controlled} frame. Sampling is frozen before semantic judging within model $\times$ sport $\times$ dimension (W3/W4) strata. Each stratum records its population size $N$, sample size $n$, inclusion probability $n/N$, and survey weight $w=N/n$.

The sample contains 20,527 semantic units: 20,481 receive technically valid judgments, and 46 remain technical failures. These failures stay explicit in coverage accounting and are neither imputed nor replaced by a new sample.

A fixed Gemini-3.8-flash evaluator judges each sampled span against its archived prediction-time evidence under a frozen prompt. Its inputs exclude realized match outcomes, forecast losses, model ranks, post-event web evidence, and private reasoning. It returns one of seven labels: \textsc{Supported}, \textsc{Partially Supported}, \textsc{Contradicted}, \textsc{Not Supported}, \textsc{Unresolved}, \textsc{Unobservable}, or \textsc{Out of Scope}.

A compound span remains one evaluation unit. \textsc{Supported} requires support for all meaningful components and qualifiers. \textsc{Partially Supported} requires substantive support with an explicit remaining gap and no contradicted component. \textsc{Contradicted} requires a contradiction within the matching scope. \textsc{Not Supported} means that a complete observable archive does not support the claim, not that the claim is false. When the archive is insufficient for that negative judgment, the label remains \textsc{Unresolved}.

For W4, a substantive label also requires an explicit textual connection to changing or retaining the $H_1$ forecast.

For a Controlled model $m$, sport $s$, and dimension $d\in\{\mathrm{W3},\mathrm{W4}\}$, define the substantive denominator set
$\mathcal{S}=\{\textsc{Supported},\textsc{Partially Supported},\textsc{Contradicted},\textsc{Not Supported}\}$.
The final conditional support rate is
\begin{equation}
\widehat{\mathrm{Support}}_{m,s,d}
=
\frac{\sum_i w_i\,\mathbb{I}[Y_i=\textsc{Supported}]}
     {\sum_i w_i\,\mathbb{I}[Y_i\in\mathcal{S}]}.
\label{eq:w34_support_rate}
\end{equation}
The rate measures full support among units assigned a substantive label. \textsc{Partially Supported} enters the denominator but contributes nothing to the numerator; it is also reported separately. \textsc{Unresolved}, \textsc{Unobservable}, \textsc{Out of Scope}, and technical failures remain separate coverage categories rather than zero-valued support judgments.

The model-level values in Table~\ref{tab:field_full_profile} are equal-weight averages of the three sport-level conditional support rates. All three sports are required, and a sport does not receive more weight because it has more observable units. Sport-level intervals use the frozen conditional run/W4-pair cluster bootstrap; the model-level table reports no confidence interval.

Final W3/W4 metrics are reported only for Controlled runs. Native values remain N/A because provider interfaces do not expose traces in a standardized way, even when some intermediate material is visible.

\subsection{Human validation of the automated evaluator}
\label{app:human_validation}

Human validation addresses two questions: whether the automated labels agree with independent human judgments, and how completely the extraction recovers relevant content from the source records. The semantic frame contains 168 technically valid W3/W4 units across 42 model $\times$ sport $\times$ dimension strata. Its estimates use the inverse-inclusion-probability weights from the frozen validation design. A separate frame of 168 owners audits extraction completeness and atomicity at the owner-record level.

For semantic validation, two annotators receive the same de-identified items in different deterministic orders and return independent labels. We report results against both references, Alpha and Beta. This dual-reference approach replaced the original single-adjudicated-gold plan after annotation and preliminary inspection of agreement/results; the amendment was \textbf{post-inspection and not preregistered}. All disagreements are retained, and neither reference is selected on the basis of more favorable evaluator performance.

The release pipeline de-identified the annotation packets. No separate attestation was collected concerning annotators' use of outside tools or exposure to admin-side answers.

\paragraph{Semantic-label reliability.}
Alpha and Beta agree on 94.0\% of the 168 semantic units, with unweighted
Cohen's $\kappa=.883$ (95\% CI $[0.822,0.939]$).
Table~\ref{tab:human_validation} compares the automated evaluator with each
reference using inverse-inclusion-probability weights from the frozen
validation design. Agreement is 90.6\% against Alpha and 89.5\% against
Beta; weighted macro-F1 is .909 and .884, respectively. Macro-F1 averages
classwise F1 over the union of classes present in the reference or automated
predictions; classes absent from both are omitted. Both references exceed the unchanged semantic validation thresholds
(agreement $\ge .80$, macro-F1 $\ge .70$, and recall $\ge .50$ for every
reference class with at least 10 sampled examples). These results validate
semantic labeling on the sampled frame. Automated atomicity accuracy is not
estimable because the direct-judge pipeline does not produce a frozen
atomicity prediction.

\begin{table}[t]
\caption{\textbf{Human validation of W3/W4 semantic labels.}
Agreement and macro-F1 use inverse-inclusion-probability weights from the
frozen validation design; intervals use 5,000 stratified owner-cluster
bootstrap replicates. Alpha and Beta remain separate references under the
post-inspection dual-reference amendment.}
\label{tab:human_validation}
\centering
\small
\setlength{\tabcolsep}{5pt}
\begin{tabular}{llrr}
\toprule
\textbf{View} & \textbf{Reference} &
\textbf{Agreement (95\% CI)} & \textbf{Macro-F1 (95\% CI)} \\
\midrule
All & Alpha & .906 $[.845,.959]$ & .909 $[.821,.956]$ \\
All & Beta  & .895 $[.828,.952]$ & .884 $[.772,.943]$ \\
W3  & Alpha & .905 $[.836,.964]$ & .884 $[.728,.952]$ \\
W3  & Beta  & .901 $[.825,.966]$ & .858 $[.673,.946]$ \\
W4  & Alpha & .910 $[.829,.976]$ & .908 $[.828,.971]$ \\
W4  & Beta  & .850 $[.754,.932]$ & .833 $[.724,.922]$ \\
\bottomrule
\end{tabular}
\end{table}

The class-level audit is necessarily uneven.  \textsc{Supported},
\textsc{Partially Supported}, \textsc{Unresolved}, and
\textsc{Out of Scope} have enough representation for the planned
reference-class checks, and both references meet the recall threshold for
classes with $n\ge10$.  \textsc{Contradicted} appears only once in each
human reference, while \textsc{Not Supported} and \textsc{Unobservable} do
not appear in the semantic sample.  We therefore do not infer reliable
class-specific performance for those rare or absent labels.  Abstention-like
labels are retained in the seven-label confusion matrices rather than
dropped to inflate agreement.

\paragraph{Dependence-aware uncertainty.}
Confidence intervals in this human-validation section use 5,000 percentile
bootstrap replicates with seed 20260921. Resampling is stratified by the frozen semantic strata and
performed at the owner-cluster level, carrying together all sampled units
belonging to the same owner; inverse-inclusion-probability weights from the
frozen validation design are retained. Owner-audit
intervals analogously resample owner rows within their frozen strata.  These
are design-aware bootstrap intervals conditional on the validation sample,
not IID-row or exact finite-population intervals.

\paragraph{Extraction completeness and atomicity.}
The owner audit examines completeness of the extracted material at the owner-record level. Weighted by inverse inclusion probability, W3 completeness is 83.3\% YES (95\% CI $[77.7,88.9]$), 4.2\% NO, 10.9\% UNCERTAIN, and 1.7\% NO-SOURCE. W4 is less complete: 28.9\% YES ($[19.6,38.6]$), 52.4\% NO ($[41.7,63.1]$), and 18.7\% UNCERTAIN ($[11.1,27.3]$).

These percentages describe owner-level judgments, not the fraction of individual semantic units omitted. They show that W4 extraction does not recover all observable revision-support objects. Accordingly, Table~\ref{tab:field_full_profile} measures support conditional on an extracted revision unit receiving a substantive label in $\mathcal{S}$, rather than coverage of the full revision-support record.

The auxiliary atomicity audit reports weighted YES/UNCERTAIN proportions of 57.9\%/40.4\% for W3 and 87.0\%/12.6\% for W4, with essentially no explicit NO judgments. These are human characterizations of the sampled owner records, not accuracy estimates for an automated atomicity predictor.

\begin{revblock}
\subsection{Independent Two-Annotator W4 Extraction-Sensitivity Audit}
\label{app:w4_audit_new}

To evaluate whether incomplete W4 extraction distorts aggregate revision-support estimates, we conduct an independent two-annotator audit on $80$ $H_2$ owner records spanning $65$ events. Note that the $28.9\%$ YES figure reported in Section~\ref{app:human_validation} measures the proportion of whole owner records judged completely extracted with zero omissions, rather than unit-level fact recall.

Across $563$ fixed automatically extracted spans, independent human references A and B agree on $532/563 = 94.5\%$ of labels. Among the $169$ spans carrying valid archived automated labels, automated-to-human agreement is $152/169 = 89.9\%$ against A and $158/169 = 93.5\%$ against B. Both annotators independently confirmed $9$ eligible omitted revision reasons occurring within the exact same $6$ owner records. Holding the original extracted spans and human labels fixed and adding only these confirmed omissions across the $72$ owner records with comparable pre- and post-addition denominators shifts weighted mean W4 from $0.4343$ to $0.4432$ for reference A ($+0.0089$, or $+0.89$ percentage points) and from $0.4396$ to $0.4485$ for reference B ($+0.0089$, or $+0.89$ percentage points; unweighted shift $+1.81$ percentage points). This audit bounds the impact of confirmed omissions on sample-level conditional W4 means, while not claiming unconditional total fact recall or invariance of downstream fixed-effect regressions.
\end{revblock}

\section{Exploratory Prospective STEP Study}
\label{app:intervention}

\subsection{From FIELD analysis to STEP}

The intervention study translates three observations from the primary
evaluation into a structured forecasting procedure:
(i) endpoint quality is associated with trajectory quality;
(ii) $H_2$ is a sequential updating problem; and
(iii) evidence gathering does not automatically translate into calibrated
probabilistic judgment.

STEP consists of three components:
\textbf{S}tate/Trajectory modeling,
\textbf{T}ransition-aware updating, and
\textbf{E}vidence-to-\textbf{P}robability projection.

\begin{table}[t]
\caption{\textbf{STEP components and their FIELD motivation.} The table summarizes the intervention logic; detailed instructions follow below.}
\label{tab:step_components_appendix}
\centering
\small
\begin{tabularx}{\textwidth}{@{}P{1.0cm}P{2.5cm}YY@{}}
\toprule
\textbf{Comp.} & \textbf{Operation} & \textbf{What it changes} & \textbf{FIELD motivation} \\
\midrule
S & State/Trajectory modeling & Represents plausible event states and trajectories before endpoint probabilities are finalized. & Endpoint quality is associated with trajectory quality. \\
T & Transition-aware updating & At $H_2$, revisits earlier premises before deciding what to retrieve and revise. & Short-horizon forecasting is a sequential refinement problem. \\
EP & Evidence-to-Probability projection & Connects evidence strength, conflict, redundancy, and uncertainty to probabilities/quantiles. & Observable evidence quality is not itself a surrogate for forecast quality. \\
\bottomrule
\end{tabularx}
\end{table}

\begin{figure}[t]
\centering
\includegraphics[width=\textwidth]{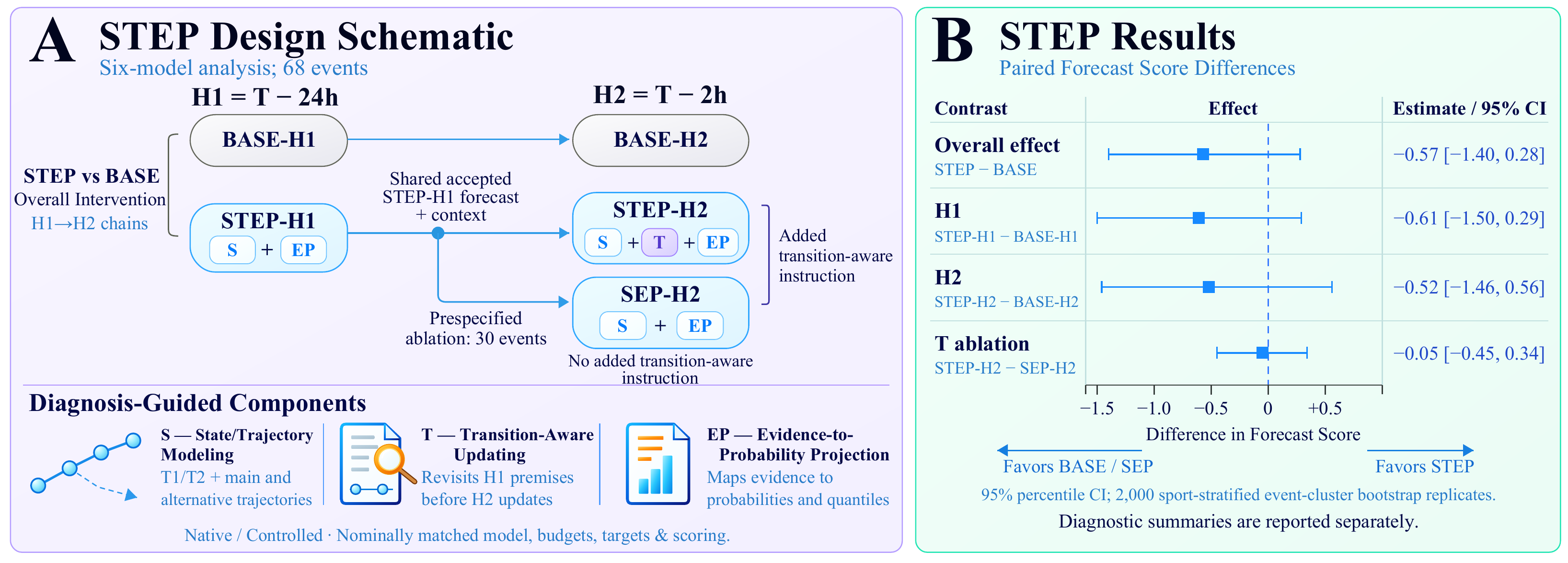}
\caption{\textbf{Prospective STEP study.}
\textbf{A}, STEP combines State/Trajectory modeling (S), Evidence-to-Probability projection (EP), and transition-aware updating (T); the pre-specified SEP ablation removes the added transition-aware instruction at $H_2$ while retaining the accepted STEP-$H_1$ history.
\textbf{B}, paired Forecast Score differences for the overall STEP--BASE effect, the two forecast horizons, and the pre-specified T ablation. Intervals are 95\% percentile bootstrap confidence intervals.}
\label{fig:step_protocol}
\end{figure}

\subsection{State/Trajectory modeling}

Before committing to the final endpoint forecast, S requires a compact
event-state representation covering relative competitive conditions,
first-score dynamics, the midpoint state, a main plausible trajectory, and
a credible alternative trajectory. The trajectory is used to inform
Outcome, Margin, and uncertainty rather than as a deterministic rule.

\subsection{Transition-aware updating}

T is applied only at $H_2$. The forecaster revisits the important premises
carried from $H_1$ and classifies them as still supported, newly resolved or
changed, contradicted, or unresolved. It then decides what additional
information, if any, should be retrieved and whether each forecast target
should be retained, increased, decreased, widened, narrowed, or materially
revised.

T does not require a categorical reversal and does not prescribe a fixed
set of ``late'' information categories.

\subsection{Evidence-to-Probability projection}

EP asks the forecaster to connect evidence explicitly to the relevant state
or target, considering direction, strength, redundancy, independence,
conflicting evidence, and residual uncertainty. Submitted probabilities and
quantiles should reflect this evidence strength and are followed by the
same necessary coherence checks used elsewhere in FIELD.

\subsection{Experimental arms and temporal lineage}

The intervention is evaluated prospectively on 68 newly registered events:
30 football, 11 basketball, and 27 baseball events.

Every event contains parallel BASE and STEP trajectories:
\[
\mathrm{BASE}_{H_1}
\rightarrow
\mathrm{BASE}_{H_2},
\]
and
\[
\mathrm{STEP}_{H_1}^{S+EP}
\rightarrow
\mathrm{STEP}_{H_2}^{S+T+EP}.
\]

A pre-specified subset of 30 events additionally includes
\[
\mathrm{SEP}_{H_2}^{S+EP},
\]
which is required to receive the same accepted STEP-$H_1$ forecast and carried context as
the full STEP-$H_2$ arm when that shared prior is verified; otherwise the
corresponding ablation comparison is not treated as lineage-matched.
On verified shared-prior, common-valid support, STEP-$H_2$ versus SEP-$H_2$
targets the incremental contribution of T after an already treated $S+EP$
history. It does not separately identify the effects of S and EP.

\subsection{Opportunity parity}

The intervention design nominally matches forecasting resources across BASE, STEP, and SEP: model backbone, Native/Controlled definition, five targets, deadlines, output schema, truth definitions, retrieval/context budgets, model-call opportunities, provider routes, retry policy, and scoring procedure. This design does not imply identical realized provider availability, retrieval delivery, or prior-context delivery across every run; those quantities are checked from the archived execution record.

In Controlled runs, STEP changes the instructions used at the existing
planning, source-selection, and finalization stages without adding retrieval
rounds. In Native runs, the same forecasting principles are incorporated
into the provider-native task request without recreating the Controlled
agent graph.

\subsection{Intervention analysis}

The primary intervention endpoint is the paired STEP--BASE difference in
Forecast Score on exact common valid support. The analysis also
reports:

\begin{itemize}
    \item the $H_1$ effect of $S+EP$;
    \item the full $H_2$ effect of $S+T+EP$;
    \item target- and facet-level effects;
    \item Native/Controlled and model-level heterogeneity;
    \item forecast coverage and execution validity; and
    \item the STEP-$H_2$ versus SEP-$H_2$ contrast on the fixed ablation
    subset.
\end{itemize}

R2--R4 and W1--W4 are secondary diagnostic and manipulation-check outcomes
rather than additional success criteria. The pre-specified primary endpoint
remains the paired Forecast Score difference. Increases in search volume, plan
length, trajectory terminology, or forecast movement are interpreted only as
descriptive consequences of the intervention.

For each contrast, we first score both arms on their exact common-valid target support using the frozen target--facet--horizon--sport--setting aggregation. We then compute a score difference for each model and average those differences equally across the six analyzable models to obtain the panel estimate.

Intervals use 2,000 sport-stratified event-cluster bootstrap replicates with seed \texttt{20260909}; all paired records from a sampled event move together. Only the overall STEP--BASE endpoint is confirmatory. Intervals for secondary contrasts are pointwise and are not adjusted for multiple comparisons.

\subsection{STEP result scope, heterogeneity, and manipulation checks}
\label{app:step_results}

\paragraph{Analysis population and execution scope.}
The six models included in the formal STEP effect analysis are
GPT-5.6-sol, Gemini-3.8-flash, Grok-4.6, Qwen3.8-max,
DeepSeek-v4-pro, and Claude-Opus-5. Kimi-K3 was excluded from STEP
effect estimation under a scope decision fixed before effect analysis:
provider/route failures prevented the intended two-horizon intervention
from being realized on comparable support. No $H_1$-only,
Controlled-only, pooled, or model-specific Kimi estimate is included.
This restriction applies only to the intervention study and does not
modify the primary FIELD evaluation.

The STEP--BASE primary analysis uses exact event--model--setting--horizon--
target common support and the same frozen scoring/reference hierarchy as
the primary FIELD evaluation. The pre-specified overall estimate is
$-0.5676$ Forecast Score points with 95\% CI $[-1.3953,\,0.2777]$ across
68 events and 8,095 paired target positions. $H_1$ and $H_2$ estimates are
$-0.6140$ ($[-1.5016,\,0.2900]$) and $-0.5212$
($[-1.4591,\,0.5574]$), respectively. The fixed 30-event STEP--SEP
$H_2$ ablation is $-0.0456$ ($[-0.4500,\,0.3373]$).

\begin{table}[t]
\caption{\textbf{Prospective STEP effect decomposition.}
Panel A reports aggregate contrasts in Forecast Score. Panel B reports the
complete panel-level facet and target decomposition using reference-relative
score differences. Positive values favor STEP; negative values favor BASE or
SEP in the corresponding contrast. Only the overall STEP--BASE contrast is
the pre-specified primary endpoint. Secondary intervals are pointwise 95\%
percentile bootstrap intervals without multiplicity adjustment.}
\label{tab:step_full_effects}
\centering
\footnotesize
\setlength{\tabcolsep}{3pt}

\textbf{Panel A: Aggregate contrasts}

\smallskip
\begin{tabular*}{\textwidth}{@{\extracolsep{\fill}}lrl@{}}
\toprule
Contrast & $\Delta$ Forecast Score & 95\% CI \\
\midrule
STEP--BASE overall & -0.57 & [-1.40, +0.28] \\
\quad $H_1$ & -0.61 & [-1.50, +0.29] \\
\quad $H_2$ & -0.52 & [-1.46, +0.56] \\
\quad Native & -0.22 & [-1.43, +0.93] \\
\quad Controlled & -0.91 & [-2.44, +0.82] \\
STEP--SEP $H_2$ overall & -0.05 & [-0.45, +0.34] \\
\bottomrule
\end{tabular*}

\medskip
\textbf{Panel B: Facet and target decomposition}

\smallskip
\begin{tabular*}{\textwidth}{@{\extracolsep{\fill}}lrlrl@{}}
\toprule
Metric & STEP--BASE & 95\% CI & STEP--SEP $H_2$ & 95\% CI \\
\midrule
Outcome      & -0.11 & [-1.52, +1.32] & -0.76 & [-1.49, -0.11] \\
Distribution & -0.72 & [-1.81, +0.58] & +0.56 & [-0.18, +1.24] \\
Trajectory   & -0.87 & [-1.87, +0.06] & +0.06 & [-0.35, +0.43] \\
Margin       & -0.50 & [-1.76, +1.01] & -0.35 & [-1.45, +0.60] \\
Total        & -0.95 & [-2.58, +0.84] & +1.46 & [+0.51, +2.48] \\
T1           & +0.03 & [-1.51, +1.43] & -0.22 & [-0.72, +0.35] \\
T2           & -1.76 & [-3.05, -0.57] & +0.34 & [-0.32, +0.92] \\
\bottomrule
\end{tabular*}
\end{table}

\paragraph{Exploratory responder stability.}
Event-level gains are exploratory summaries derived from the frozen paired
support and are not additive components of the primary estimator. The 59
events with complete event-level gains each contain all 120 paired positions
across six models, two settings, two horizons, and five targets; the remaining
nine events retain partial paired support and remain included in the 68-event
primary analysis. Among the 59 complete events, 28 gains are positive and 31
are negative. $H_1$ and $H_2$ gains have Spearman $\rho\approx0.63$; 42/59
events retain the same sign, and 20/28 positive-gain events are positive at
both horizons. Leave-one-event-out primary estimates range from approximately
$-0.66$ to $-0.34$, so removing any single event does not reverse the sign of
the primary estimate.

The setting comparison is exploratory. On each setting's own evaluable
support, the median event-level gain is about $+0.53$ for Native ($n=64$) and
$-0.77$ for Controlled ($n=63$). On the 59 events jointly evaluable in both
settings, the Native median is $+0.21$, and Native exceeds Controlled for
38/59 events. These setting-specific summaries use different evaluable
supports and are reported separately; no ex-ante responder model is estimated.

\paragraph{Frozen diagnostic checks.}
The forecast diagnostics capture different changes under STEP. R2 uses the primary FIELD evaluation's cell-level calibration definition. Averaged across six models and both settings, categorical accuracy rises from 0.5729 to 0.5778, but ECE also rises from 0.1497 to 0.1578 and mean Brier loss from 0.2540 to 0.2557. Thus, the small accuracy increase is not accompanied by improved calibration.

R3 shows modestly better coherence: the violation rate falls from 0.0562 to 0.0525 and the coherence gap from 0.00245 to 0.00183. R4 uses verified delivered own-arm $H_1\!\rightarrow H_2$ lineages with the unchanged reference normalization. Its pooled descriptive mean difference in five-target update gain is near zero ($4.2\times10^{-5}$), combining opposite setting directions (Native $+0.00429$, Controlled $-0.00422$). These R3/R4 summaries are descriptive diagnostics, not causal mediation estimates.

For Controlled traces, mean W1 topic pursuit falls from 0.7753 to 0.7444 and declared W2 search requests from 10.69 to 10.52. These are changes in observable behavior, not improvements or failures by definition: neither measure is intrinsically ordered. In particular, the intervention does not increase average declared search volume on this support.

\paragraph{W3/W4 applicability.}
STEP shares the primary evaluation's fixed Gemini semantic judge, prompt, and schema validator. Candidate extraction has a different provenance: STEP uses Gemini only, whereas the primary frame includes Gemini and Luna outputs. STEP contains 10,540 sampled units, with 10,528 technically valid judgments and 12 residual technical failures.

These judgments support descriptive W3/W4 summaries for each arm. BASE, STEP, and SEP were sampled independently, and no paired semantic effect estimator with a fixed aggregation and weighting rule was specified. BASE--STEP and STEP--SEP W3/W4 effects therefore remain \textsc{Not Estimable}.

\subsection{Response patterns and illustrative intervention cases}
\label{app:step_cases}

The population-level results above average over substantial event-level heterogeneity. We therefore provide two complementary descriptive views. First, we summarize recurrent response patterns on the frozen event-level responder table. Second, we inspect a small set of positive and negative cases to illustrate how the same structured intervention can either improve or degrade forecasts. These cases are selected post hoc for complete support and strong cross-model sign consistency, not for population inference, and they do not define a deployable responder rule.

\paragraph{Recurring positive responses.}
Positive responses recur across models as well as horizons. Of the 28 positive-gain events described above, 20 improve for at least four of the six analyzable models. These events span all three sports: 11 football, 3 basketball, and 6 baseball events. Together with the temporal patterns reported above, this shows that observed gains are not confined to one model, sport, or forecasting cutoff. The pattern remains exploratory and does not identify in advance which events will benefit.

\paragraph{Negative-response forensics.}
The 31 negative-gain events also show recurrent degradation. Twenty-two are
negative at both horizons; Controlled response is negative at $H_1$ for
28/31 and at $H_2$ for 27/31. In the pooled event-weighted summary, BASE
Outcome top-label accuracy is 0.620 for negative-gain events versus 0.485
for positive-gain events. After STEP, negative-gain events more often change
a correct Outcome label to an incorrect one than repair an incorrect label
(4.44\% vs.\ 1.88\%), whereas positive-gain events show the reverse pattern
(1.94\% vs.\ 4.32\%). The 50\% predictive-interval coverage changes by
$-1.68$ and $+2.98$ percentage points, respectively. In Controlled runs,
negative-gain events also lose more opened sources ($-0.39$ per run on
average) and successful observations ($-0.54$) than positive-gain events
($-0.13$ and $-0.16$). Because these groups are defined by observed STEP--BASE gains, these
post-hoc profiles are descriptive. They are compatible with misdirected
refinement or scaffold interference, but do not establish a causal mechanism
or a prospective rule for identifying which events will benefit from STEP.

\begin{table}[t]
\caption{\textbf{Illustrative positive and negative STEP cases.}
Event gains aggregate the frozen event-level STEP--BASE response across
models, settings, horizons, and targets. Cases are descriptive examples
selected for complete support and cross-model consistency. Registered start
times in UTC uniquely identify the corresponding events.}
\label{tab:step_cases}
\centering
\footnotesize
\setlength{\tabcolsep}{3pt}
\renewcommand{\arraystretch}{1.10}
\begin{tabularx}{\textwidth}{@{}P{3.25cm}rP{1.05cm}P{3.05cm}Y@{}}
\toprule
\textbf{Event / registered start} &
\textbf{Gain} &
\textbf{Models +} &
\textbf{Response pattern} &
\textbf{Illustrative forecast/process change} \\
\midrule

ADO Den Haag--SC Cambuur\newline
\textit{Football; 2026-09-19 14:30 UTC}
&
$+3.98$ & 5/6 &
Positive at both horizons and both settings; all five target gains are positive.
&
Controlled runs show slightly more opened/successfully observed evidence;
mean $q_{.50}$ absolute error improves for Margin
($0.33\!\to\!0.21$) and Total ($1.04\!\to\!0.96$).
\\

Cleveland Guardians--Athletics\newline
\textit{Baseball; 2026-09-19 22:10 UTC}
&
$+2.67$ & 6/6 &
Positive at both horizons and both settings; all five target gains are positive.
&
Mean probability on the realized Outcome rises from 0.618 to 0.632;
Controlled runs add 1.42 successful observations per run on average.
\\

FC Bayern M\"unchen--1. FC Union Berlin\newline
\textit{Football; 2026-09-18 18:30 UTC}
&
$-5.53$ & 0/6 &
Negative at both horizons and both settings; all five target gains are negative.
&
BASE assigns 0.848 probability to the realized Outcome; STEP lowers it to
0.835, while mean $q_{.50}$ absolute error worsens for Margin
($4.42\!\to\!4.88$) and Total ($3.08\!\to\!3.42$).
\\

Valencia Basket--FC Barcelona\newline
\textit{Basketball; 2026-09-19 19:00 UTC}
&
$-4.66$ & 1/6 &
Negative at both horizons and both settings; strongest losses appear in
Outcome and T2.
&
Mean probability on the realized Outcome falls from 0.540 to 0.509 and
top-label accuracy from 0.667 to 0.500; Controlled runs open 1.67 fewer
sources per run on average.
\\

\bottomrule
\end{tabularx}
\end{table}

\paragraph{Interpretation.}
The positive cases illustrate that the FIELD-derived intervention can improve forecasts across different sports, horizons, and models, sometimes alongside better quantitative placement or richer realized evidence use. The negative cases show why the same structure should not be interpreted as a universal recipe: explicit re-representation and re-projection can perturb an already strong forecast, concentrate probability around a worse center, or interact poorly with an existing forecasting scaffold. The case evidence therefore supports a conservative interpretation of STEP: FIELD-derived insights can be operationally useful, but their application should remain modular, prospectively evaluated, and sensitive to the surrounding forecasting process.
\begin{revblock}
\section{Subsequent 62-Event Prospective Cohort: Replication and TRAJ/STEP Evaluation}
\label{app:new_cohort_62}

\subsection{Cohort Design, Eligibility, and Pooled Summary Specification}

To evaluate FIELD's continuing prospective operation and test whether trajectory-focused prompting improves forecasts, we registered an independent prospective cohort of $62$ events ($22$ football, $20$ basketball, and $20$ baseball, including $17$ pre-event authorized same-category schedule replacements). Across nine logged models, the cohort comprises $6,696$ registered run opportunities and $6,565$ strictly qualified five-target forecasts ($3,311$ at $H_1$ and $3,254$ at $H_2$), with incomplete or invalid runs retained in availability accounting rather than imputed.

Consistent with the primary intervention study (Appendix~\ref{app:intervention}), we evaluate the six analyzable models (\emph{GPT-5.6-sol}, \emph{Gemini-3.8-flash}, \emph{Grok-4.6}, \emph{Qwen3.8-max}, \emph{DeepSeek-v4-pro}, and \emph{Claude-Opus-5}) across three arms under matched budgets and horizons: unchanged \textbf{BASE}, a trajectory-only prompt (\textbf{TRAJ}, applying component S without EP or T), and full \textbf{STEP}. We report a supplementary, post-hoc cross-execution-stratum pooled summary restricted to the exact intersection of $7,232$ strict common-support event--model--setting--horizon--target positions ($21,696$ target-level predictions across all $62$ events, out of $7,440$ theoretical six-model positions). Sports are weighted proportionally to their event counts ($22/62$ football, $20/62$ basketball, $20/62$ baseball), while models, settings (Native/Controlled), and horizons ($H_1$/$H_2$) are equally weighted under the standard five-target hierarchy ($1/3$ Outcome, $1/6$ each for Margin, Total, $T1$, and $T2$). Confidence intervals use $10,000$ sport-stratified event-cluster bootstrap replicates (\texttt{seed=20261107}).

\begin{table}[t]
\color{black}
\caption{\textbf{Supplementary 62-event prospective cohort: pooled Forecast Score and execution-sensitivity checks.}
Evaluated across the six-model panel on $7,232$ strict common-support target positions with event-count-proportional sport weights ($22/62, 20/62, 20/62$) and $10,000$ sport-stratified event-cluster bootstrap replicates.}
\label{tab:new_62_pooled}
\centering
\small
\setlength{\tabcolsep}{4pt}
\begin{revtablefit}
\begin{tabular}{@{}lrrl@{}}
\toprule
\textbf{Metric / Sensitivity specification} & \textbf{Estimate} & \textbf{95\% CI} & \textbf{97.5\% CI / Notes} \\
\midrule
BASE Forecast Score & 5.84 & $[-0.83, +11.65]$ & Unchanged baseline arm \\
TRAJ Forecast Score & 6.01 & $[-0.46, +11.65]$ & Trajectory-only instruction (S) \\
STEP Forecast Score & 6.40 & $[+0.03, +12.07]$ & Full STEP instruction (S+EP / S+T+EP) \\
\midrule
TRAJ $-$ BASE & $+0.17$ & $[-0.91, +1.31]$ & 97.5\% CI $[-1.07, +1.47]$ \\
STEP $-$ BASE & $+0.56$ & $[-0.52, +1.71]$ & 97.5\% CI $[-0.69, +1.88]$ \\
STEP $-$ TRAJ & $+0.39$ & $[-0.52, +1.26]$ & Exploratory bundled difference \\
\midrule
STEP $-$ BASE (excl.\ emergency-window records) & $+0.56$ & --- & Exact point estimate $+0.5635$ \\
STEP $-$ BASE (excl.\ Gemini Native search-wire) & $+0.57$ & --- & Exact point estimate $+0.5704$ \\
STEP $-$ BASE (excl.\ both record subsets) & $+0.57$ & --- & Exact point estimate $+0.5720$ \\
\bottomrule
\end{tabular}
\end{revtablefit}
\end{table}

\subsection{Results, Execution Sensitivity, and Observational Replication}

As summarized in Table~\ref{tab:new_62_pooled}, pooled point estimates favor both structured variants over BASE ($\text{TRAJ}-\text{BASE}=+0.1674$; $\text{STEP}-\text{BASE}=+0.5619$), but all paired confidence intervals include zero, providing no confirmatory evidence of an average score gain. Excluding emergency-window records or special Gemini Native search-wiring records leaves the $\text{STEP}-\text{BASE}$ point estimate virtually unchanged ($+0.5619 \rightarrow +0.5720$).

Within untreated $H_1$ \textbf{BASE} records on this new cohort, standardized trajectory quality again exhibits a positive fixed-effects association with Outcome quality across all three eligible audit-defined execution subsets of the six-model panel ($60$ total events across the three subsets; Table~\ref{tab:new_62_traj_subsets}). While \textbf{TRAJ} visibly increases trajectory-oriented retrieval actions, these manipulation shifts do not yield a statistically decisive average reduction in Outcome loss.

\begin{table}[t]
\color{black}
\caption{\textbf{Trajectory--Outcome quality associations in untreated $H_1$ BASE records (62-event cohort).}
Fixed-effects regressions include event, model, and setting fixed effects with event-clustered 95\% confidence intervals across the three eligible audit-defined execution subsets ($60$ events total).}
\label{tab:new_62_traj_subsets}
\centering
\small
\setlength{\tabcolsep}{5pt}
\begin{revtablefit}
\begin{tabular}{@{}lrrcc@{}}
\toprule
\textbf{Eligible execution subset} & \textbf{Events} & \textbf{Records} & \textbf{$\beta$ per SD} & \textbf{95\% CI} \\
\midrule
Subset 1 & 17 & 102 & $+0.118$ & $[0.044, 0.192]$ \\
Subset 2 & 24 & 144 & $+0.267$ & $[0.171, 0.363]$ \\
Subset 3 & 19 & 114 & $+0.482$ & $[0.381, 0.584]$ \\
\bottomrule
\end{tabular}
\end{revtablefit}
\end{table}

\section{Independent 33-Event Two-Stage Process Exploration}
\label{app:two_stage_33}

\subsection{Two-Stage Commitment Protocol}

To isolate whether explicitly committing to intermediate trajectory and first-score predictions before final endpoint judgment improves accuracy, we conducted a separate prospective exploration on $33$ events ($17$ NBA basketball and $16$ baseball) across three original models (\emph{GPT-5.6-sol}, \emph{Gemini-3.8-flash}, and \emph{Claude-Opus-5}) in the \textbf{Controlled} setting at $H_1$ ($99$ matched event--model pairs; $198$ final forecasts; $297$ evaluable target pairs). Within each event--model pair, both arms share identical frozen external retrieval evidence and matched two-stage call budgets, with $198/198$ Stage-2 artifact deliveries verified. In \textbf{GENERAL}, Stage~1 produces an unconstrained analysis memo before Stage~2 submits the final forecast. In \textbf{PROCESS}, Stage~1 explicitly commits to and locks $T1$/$T2$ probabilities alongside primary and alternative game trajectories, which are then passed as a frozen artifact before the Stage-2 endpoint forecast is submitted.

\subsection{Outcome and Score-Distribution Results}

The primary pre-committed endpoint is Outcome half-Brier loss (lower is better), averaged equally across the three models and two sports with $10,000$ sport-stratified event-cluster bootstrap replicates (\texttt{seed=20261109}). Mean Outcome half-Brier loss is $0.2316$ for GENERAL versus $0.2285$ for PROCESS, yielding a favorable point-estimate reduction of $+0.00316$ (95\% CI $[-0.00446, +0.01126]$) whose confidence interval spans zero (Table~\ref{tab:two_stage_33_results}). Descriptive splits show small positive point-estimate reductions in both sports ($+0.00385$ in basketball; $+0.00248$ in baseball) and all three models ($+0.00540$ for \emph{GPT-5.6-sol}; $+0.00355$ for \emph{Gemini-3.8-flash}; $+0.00053$ for \emph{Claude-Opus-5}).

However, secondary Margin and Total WIS losses (reported in native sport units without cross-sport pooling) do not show parallel improvements, with PROCESS exhibiting slightly higher mean WIS across all four sport--target combinations. Because post-event $T1$/$T2$ ground truth and W3/W4 semantic judging were not collected for this separate experiment, these results are reported strictly as an exploratory probe of observable two-stage submission order rather than a five-target Forecast Score comparison or evidence of latent reasoning order.

\begin{table}[t]
\color{black}
\caption{\textbf{Independent 33-event matched two-stage exploration (GENERAL vs.\ PROCESS).}
Controlled setting at $H_1$ across $99$ matched event--model pairs ($17$ NBA, $16$ baseball; three models) sharing frozen retrieval evidence. Positive $\text{GENERAL}-\text{PROCESS}$ values indicate lower loss for PROCESS.}
\label{tab:two_stage_33_results}
\centering
\small
\setlength{\tabcolsep}{4pt}
\begin{revtablefit}
\begin{tabular}{@{}llrrrl@{}}
\toprule
\textbf{Target / Metric} & \textbf{Scope} & \textbf{Pairs} & \textbf{GENERAL} & \textbf{PROCESS} & \textbf{GENERAL $-$ PROCESS} \\
\midrule
Outcome (half-Brier $\downarrow$) & Overall (equal sport/model) & 99 & 0.2316 & 0.2285 & $+0.00316$ ($[-0.00446, +0.01126]$) \\
Outcome (half-Brier $\downarrow$) & Basketball (NBA, 17 events) & 51 & 0.1980 & 0.1941 & $+0.00385$ (descriptive) \\
Outcome (half-Brier $\downarrow$) & Baseball (16 events) & 48 & 0.2653 & 0.2628 & $+0.00248$ (descriptive) \\
\midrule
Margin (WIS $\downarrow$) & Basketball (native points) & 51 & 10.304 & 10.725 & $-0.421$ (descriptive) \\
Margin (WIS $\downarrow$) & Baseball (native runs) & 48 & 2.375 & 2.452 & $-0.077$ (descriptive) \\
Total (WIS $\downarrow$) & Basketball (native points) & 51 & 8.085 & 8.250 & $-0.165$ (descriptive) \\
Total (WIS $\downarrow$) & Baseball (native runs) & 48 & 1.755 & 1.761 & $-0.006$ (descriptive) \\
\bottomrule
\end{tabular}
\end{revtablefit}
\end{table}
\end{revblock}

\end{document}